\pdfoutput=1
\def\TerraWeldArxiv{1}
\def\withappendix{}

\documentclass[10pt,twocolumn,letterpaper]{article}
\usepackage[T1]{fontenc}

\ifdefined\TerraWeldArxiv
  \usepackage[pagenumbers]{cvpr}
\else
  \usepackage[review]{cvpr}
\fi

\usepackage{xspace}
\usepackage{placeins}
\newcommand{\method}{TerraWeld\xspace}
\newcommand{\alignmodel}{TerraAlign\xspace}
\newcommand{\initmodel}{TerraInit\xspace}
\newcommand{\fixmodel}{TerraFix\xspace}
\newcommand{\spotweld}{3D Spot-Welding\xspace}

\definecolor{cvprblue}{rgb}{0.21,0.49,0.74}
\usepackage[pagebackref,breaklinks,colorlinks,allcolors=cvprblue]{hyperref}
\hypersetup{pdftitle={TerraWeld: Persistent 3D Worlds from Imperfect Generated Views}, pdfauthor={}}

\def\confName{CVPR}
\def\confYear{2027}

\title{TerraWeld: Persistent 3D Worlds from Imperfect Generated Views}

\ifdefined\TerraWeldArxiv
  \newcommand{\TerraWeldAuthor}[2]{#1\textsuperscript{#2}}
\author{%
  {\normalsize
   \TerraWeldAuthor{Yuning Gong}{1,2,*}\quad
   \TerraWeldAuthor{Chenjie Cao}{2,*}\quad
   \TerraWeldAuthor{Tengfei Wang}{2,\textdagger}\quad
   \TerraWeldAuthor{Yisu Zhang}{2}\quad
   \TerraWeldAuthor{Xuhui Zuo}{2}\quad
   \TerraWeldAuthor{Junta Wu}{2}}\\[2pt]
  {\normalsize
   \TerraWeldAuthor{Zhenwei Wang}{2}\quad
   \TerraWeldAuthor{Yuanyuan Gao}{3}\quad
   \TerraWeldAuthor{Yangfu Li}{2,5}\quad
   \TerraWeldAuthor{Hao Yu}{2,4}\quad
   \TerraWeldAuthor{Yanci Zhang}{1,\textdagger}\quad
   \TerraWeldAuthor{Chunchao Guo}{2,\textdagger}}\\[5pt]
  {\small
   \textsuperscript{1}\,Sichuan University\quad
   \textsuperscript{2}\,Tencent\quad
   \textsuperscript{3}\,The Hong Kong University of Science and Technology}\\[1pt]
  {\small
   \textsuperscript{4}\,Zhejiang University\quad
   \textsuperscript{5}\,East China Normal University}%
}
\hypersetup{%
  pdfauthor={Yuning Gong, Chenjie Cao, Tengfei Wang, Yisu Zhang, Xuhui Zuo, Junta Wu, Zhenwei Wang, Yuanyuan Gao, Yangfu Li, Hao Yu, Yanci Zhang, Chunchao Guo},
  pdfsubject={arXiv preprint}%
}

\else
\author{First Author\\
Institution1\\
Institution1 address\\
{\tt\small firstauthor@i1.org}
\and
Second Author\\
Institution2\\
First line of institution2 address\\
{\tt\small secondauthor@i2.org}
}
\fi

\begin{document}
\maketitle
\ifdefined\TerraWeldArxiv
{\renewcommand\thefootnote{}\footnotetext{* Equal contribution.\quad \textdagger~Corresponding authors.}}%
\fi
\begin{abstract}
World generation requires high-quality novel views as well as persistent 3D reconstructions that preserve scene structure and texture detail at novel viewpoints.
We present \textbf{\method}, which reconstructs persistent 3D Gaussian scenes from sparse generated panoramas by first building a geometric scaffold and then welding visual details into it one location at a time.
We refine geometry predicted by a camera-conditioned feed-forward 3D reconstruction model through patch-wise depth alignment (\alignmodel) to reduce cross-view surface separation and establish a coherent scene scaffold.
A tailored feed-forward Gaussian predictor (\initmodel) then initializes scene attributes to improve rendering at novel viewpoints while preserving the recovered geometry.
For scene refinement, our location-wise scene-welding strategy (\spotweld) samples scene locations one at a time. At each location, we render directional views spanning the surroundings and restore them with a single-step, reference-conditioned diffusion transformer (\fixmodel).
We keep the restored targets fixed and perform multiple Gaussian updates to consolidate local texture details before moving on.
Experiments on 50 scenes show higher mean visual-quality and aesthetic scores and lower mean tracking and flow-cycle errors than the compared reconstruction baselines.
Ablation studies support the roles of depth alignment and learned initialization, while target reuse reduces restoration calls relative to per-step refresh.
\par\vspace{3pt}\noindent{\normalfont\small\textbf{Project page:} \href{https://ealicesora.github.io/TerraWeld/}{https://ealicesora.github.io/TerraWeld/}}
\end{abstract}

\section{Introduction}
\label{sec:intro}

\begin{figure*}[t]
  \centering
  \includegraphics[width=\textwidth]{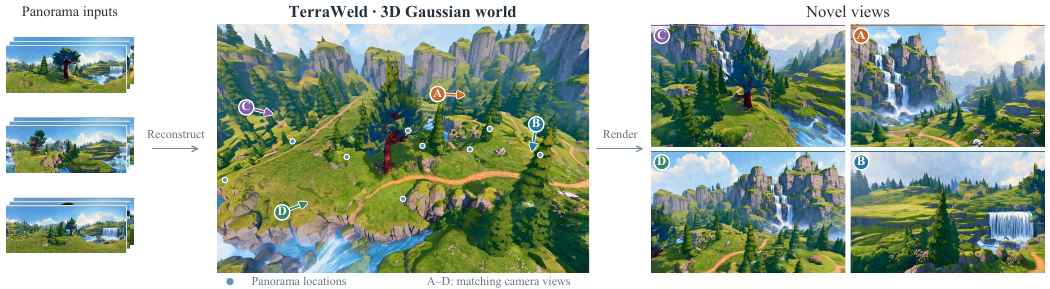}
  \caption{\textbf{From sparse generated panoramas to a persistent, explorable 3D Gaussian world.} \method reconciles cross-view geometry and consolidates restored details in one scene (center) for direct novel-view rendering (right, A--D). Blue dots mark input panorama locations. A--D markers and arrows indicate novel-view cameras and directions.}
  \label{fig:teaser}
\end{figure*}

3D-based world generation aims to create persistent, explorable environments from text or sparse visual inputs~\cite{fridman2023scenescape,shriram2024realmdreamer,yu2025wonderworld,liang2024wonderland,schneider2025worldexplorer,hyworld2026,shen2026lyra2}.
Commercial systems such as Marble~\cite{worldlabs2026marble11} and Echo~\cite{spaitial2026echo2} bring this goal to practical world creation and editing.
Much of the recent progress, however, focuses on novel-view synthesis (NVS) and interactive video generation~\cite{deepmind2025genie3,sun2025worldplay,xu2026wonder,yu2026worldcrafter,zhang2026worldplay2}.
Reconstructing these generated observations into a consistent 3D scene while preserving structure and fine texture remains challenging.

Across generated views of a shared scene, geometric and appearance discrepancies can lead to duplicated surfaces and blurred textures during reconstruction.
Existing methods mitigate these issues through deformation-aware Gaussian optimization~\cite{hoellein2026world} or iterative restoration of rendered views and scene refitting~\cite{sun2026abot,wu2025difix3d}, but residual inconsistencies can still wash out fine details during optimization.

We present \textbf{\method}, a framework for reconstructing persistent 3D Gaussian scenes from sparse generated panoramas (\cref{fig:teaser}).
\emph{Our core idea is to first establish a geometric scaffold and then weld texture details into it one location at a time.}
With reliable geometry as the foundation, we refine local textures and fine details through repeated updates at each location, consolidating them in the shared 3D representation before moving on.

Specifically, we propose \alignmodel, a patch-wise depth alignment method that reduces cross-view surface separation in the initial camera-conditioned reconstruction and establishes a coherent scene scaffold.
Next, \initmodel, our tailored feed-forward Gaussian splatting (FFGS) predictor, improves initial renderings at novel viewpoints.
We train it on predicted depths to narrow the training--inference gap, using perceptual supervision for appearance and normal-based regularization to preserve surface geometry.
Finally, we introduce \fixmodel, a single-step, reference-conditioned diffusion transformer (DiT) for restoring degraded Gaussian renderings, and \spotweld, an incremental location-wise optimization strategy.
During refinement, sparse generated views serve solely as references for \fixmodel; only its restored renderings provide image supervision for Gaussian updates.
Rather than randomly switching locations at every update, \spotweld applies multiple Gaussian updates at each location to embed restored textural details in the 3D scene.
Subsequent restorations build on the progressively refined scene, promoting consistency across locations.

Our contributions are summarized below.
\begin{itemize}
  \item \textbf{Patch-wise depth alignment (\alignmodel)} to reconcile geometric inconsistencies across views and establish a reliable scene scaffold.
  \item \textbf{Tailored FFGS predictor (\initmodel)} to improve initial novel-view Gaussian renders while preserving geometry.
  \item \textbf{Location-wise welding strategy (\spotweld with \fixmodel)} to integrate restored details into the shared scene location by location via repeated updates.
\end{itemize}

\section{Related Work}
\label{sec:related}

\paragraph{Generated views and explicit worlds.}
Generative methods build explicit scenes through iterative view synthesis and fusion~\cite{fridman2023scenescape,chung2025luciddreamer,shriram2024realmdreamer,yu2025wonderworld,schneider2025worldexplorer}, panoramic lifting~\cite{zhou2024dreamscene360,yang2025layerpano3d,yang2025matrix}, video-based reconstruction~\cite{yu2024viewcrafter,liang2024wonderland,shen2026lyra2}, or multitrajectory keyframe accumulation~\cite{hyworld2026}.
We construct persistent Gaussian worlds from sparse synthesized panoramas with known cameras, combining geometric coordination with reference-conditioned generative refinement.

\paragraph{Reconstruction from imperfect geometry.}
Classical SfM/MVS pipelines~\cite{schonberger2016sfm,schonberger2016mvs,pan2024glomap,triggs1999bundle}, learned geometry and matching models~\cite{wang2024dust3r,wang2025vggt,lin2025depthanything3,leroy2024mast3r,liu2026worldmirror}, and global aligners~\cite{duisterhof2025mast3rsfm} initialize radiance fields or Gaussians~\cite{mildenhall2020nerf,barron2022mipnerf360,kerbl2023gaussian,huang2024gaussian}.
VGGT-X~\cite{liu2025vggtx} addresses foundation-model errors through global alignment and joint camera/Gaussian optimization.
H\"ollein and Nie{\ss}ner~\cite{hoellein2026world} address generated-view inconsistency through non-rigid alignment and inverse-deformation rendering.
\alignmodel coordinates depths under fixed cameras before initializing and optimizing one persistent Gaussian scene.

\paragraph{Feed-forward Gaussian rendering priors.}
Gaussian predictors learn from posed~\cite{charatan2024pixelsplat,chen2024mvsplat,ziwen2025longlrm} or unposed~\cite{ye2025noposplat,jiang2025anysplat} views; MVSplat360~\cite{chen2024mvsplat360} uses rendered features to condition wide-coverage video diffusion.
Our depth-conditioned FFGS predictor, \initmodel, complements explicit depth alignment with learned attributes.

\paragraph{Generative priors for scene refinement.}
Image priors guide 3D synthesis through synthesized views~\cite{wu2024reconfusion,gao2024cat3d}, multiview inpainting or flow~\cite{weber2024nerfiller,fischer2025flowr}, and video or autoregressive restoration~\cite{yin2025gsfixer,delutio2026artifixer}.
Difix3D+~\cite{wu2025difix3d} optimizes a scene on input views, conditions the restoration of degraded renderings on a nearby training view, and adds restored novel views to the training set.
For generated observations, \method uses input images as appearance references during scene refinement. Its image losses use targets obtained by applying \fixmodel to renderings of the shared scene. \spotweld integrates these targets through repeated Gaussian updates at each sampled location.

\section{Method}
\label{sec:method}

\begin{figure*}[t]
  \centering
  \includegraphics[width=\textwidth]{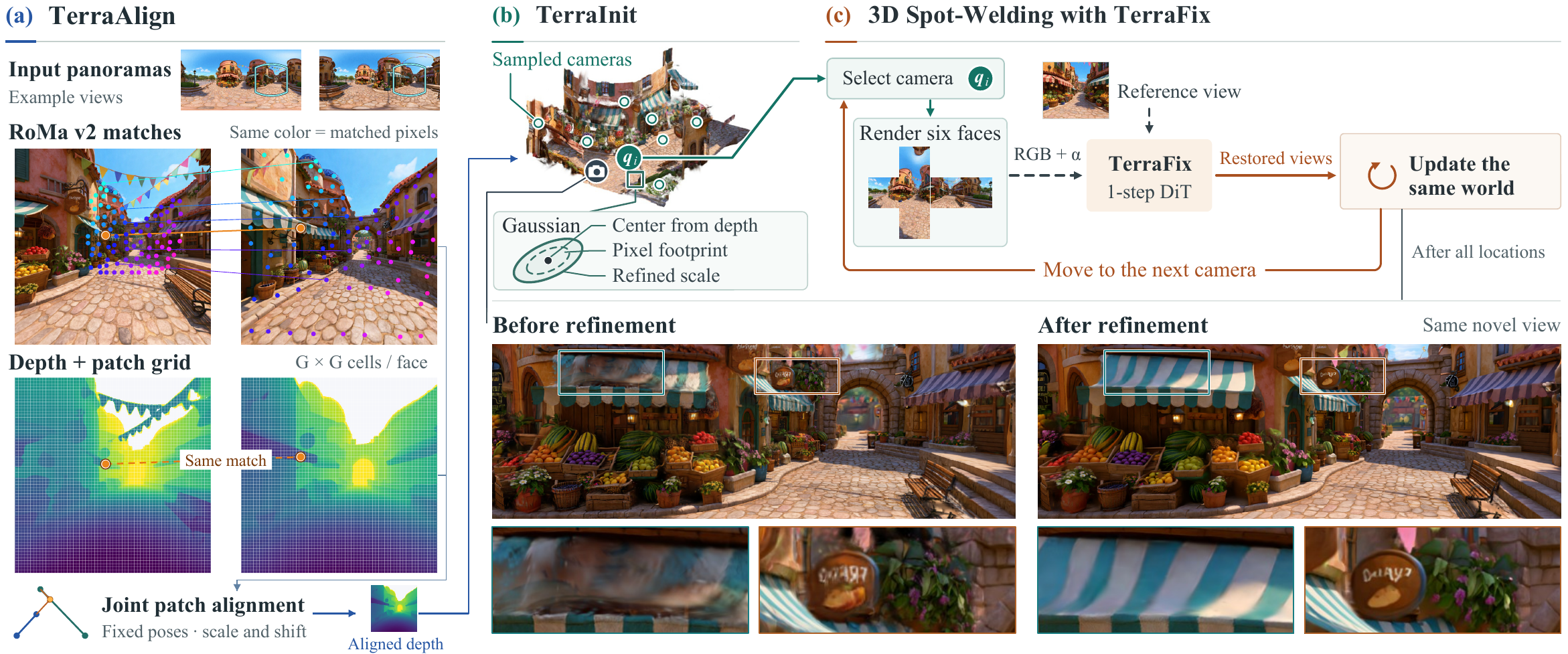}
  \caption{\textbf{Overview of \method.}
  (a) \alignmodel uses RoMa v2 correspondences to align camera-$Z$ depths with fixed camera poses. Orange dots trace one RGB correspondence onto both depth grids.
  (b) \initmodel predicts Gaussian attributes relative to each pixel's surface footprint. The inset shows scale correction.
  (c) At each sampled location, \fixmodel restores a scene rendering using its opacity and an input view as an appearance reference. \spotweld reuses the restored views as RGB targets to integrate details into the shared scene.
  Bottom renderings and insets compare the same novel view before and after refinement.}
  \label{fig:pipeline}
\end{figure*}

Given sparse panoramas $\mathcal P=\{P_i\}_{i=1}^{K}$ synthesized by an upstream novel-view generator and their known cameras $\Pi=\{\pi_i\}_{i=1}^{K}$, we construct a persistent 3D Gaussian world $\mathcal G$ with camera poses fixed.
Persistence denotes a shared representation retained for direct rendering across viewpoints and revisits.
\Cref{fig:pipeline} summarizes depth coordination with \alignmodel (\cref{sec:depth_alignment}), Gaussian initialization with \initmodel (\cref{sec:ffgs}), and reference-guided refinement with \fixmodel and \spotweld (\cref{sec:refine}).

\subsection{\alignmodel: Patch-wise Depth Alignment}
\label{sec:keyframe}
\label{sec:depth_alignment}

We initialize multiview depths and point clouds with a frozen, camera-conditioned WorldMirror~2.0 (WM2) model~\cite{liu2026worldmirror,hyworld2026}. However, feed-forward reconstruction from imperfect generated views can leave substantial cross-view geometric discrepancies.
\alignmodel reconciles conflicting depth predictions into a cross-view coordinated scaffold for Gaussian initialization and subsequent refinement.
Recent dense matchers, such as UFM~\cite{zhang2025ufm} and RoMa v2~\cite{edstedt2025romav2}, recover robust correspondences across challenging image pairs. This motivates using matches on shared content to constrain geometry even when generated views are not fully consistent. \alignmodel leverages these pairwise correspondences to jointly correct depth maps across all views while keeping camera poses fixed.
We predict camera-$Z$ depths, measured along each view's optical axis, on overlapping cube views extracted from the panoramas.

\paragraph{Learnable patch-wise scale and shift.}
Matches cover only part of each view. Inspired by the local-rigidity principle of as-rigid-as-possible (ARAP) deformation~\cite{sorkine2007arap}, we couple nearby depth corrections so that matched points can guide neighboring unmatched points while regularization preserves local shape.
We divide each view into a $G\times G$ grid of patches and assign a learnable scale $s_{i,p}>0$ and shift $b_{i,p}$ to the center of each patch $p$. Bilinear interpolation of these patch-center values yields continuous per-pixel scale and shift fields, $s_i(\mathbf u)$ and $b_i(\mathbf u)$, across neighboring patches.
Let $d_i(\mathbf u)$ be the predicted camera-$Z$ depth of pixel $\mathbf u$ in view $i$. Applying interpolated scale and shift in inverse-depth space yields corrected camera-$Z$ depth $d'_i(\mathbf u)$:
\begin{equation}
 \frac{1}{d'_i(\mathbf u)}
 = \max\!\left(\frac{s_i(\mathbf u)}{d_i(\mathbf u)}+b_i(\mathbf u),\epsilon\right).
 \label{eq:depth}
\end{equation}
Here $\epsilon>0$ keeps inverse depth positive.
The shared patch parameters propagate matching constraints into regions without direct matches, stabilizing the global alignment under uneven correspondence coverage. Since $G\ll\min(H,W)$, the patch-wise optimization variables are far fewer than the per-pixel fit.

\paragraph{Joint optimization across views.}
Before running RoMa v2~\cite{edstedt2025romav2}, we filter view pairs using camera field-of-view overlap and projected overlap estimated from the initial depths. Only surviving pairs are matched, followed by cycle and geometric filtering. With a bounded number of overlapping neighbors per view, the number of matcher calls scales as $O(K)$. Let $\mathbf c_i$, $\mathbf R_i$, and $\mathbf K_i$ denote the camera center, camera-to-world rotation, and intrinsics. For homogeneous pixel $\tilde{\mathbf u}=(u_x,u_y,1)^\top$, the corrected point is $\mathbf X'_i(\mathbf u)=\mathbf c_i+d'_i(\mathbf u)\mathbf R_i\mathbf K_i^{-1}\tilde{\mathbf u}$. For a match $m=(i,\mathbf u,j,\mathbf v)$, its 3D residual is
\begin{equation}
 g_m=\bigl\|\mathbf X'_i(\mathbf u)-\mathbf X'_j(\mathbf v)\bigr\|_2.
 \label{eq:gap}
\end{equation}
We jointly optimize all patch-center scales and shifts across views using a 3D consistency loss and regularization:
\begin{equation}
 \min_{\{s_{i,p}>0,\,b_{i,p}\}}\;
 \frac{1}{|\mathcal M|}\sum_{m\in\mathcal M}
   w_m\,\rho_\delta(g_m)
   + \mathcal{E}_{\mathrm{reg}},
 \label{eq:depth_alignment}
\end{equation}
where $w_m$ weights each match in the filtered set $\mathcal M$. The Huber penalty $\rho_\delta$ limits the influence of large residuals.
Where parallax is weak, matching alone can stretch or tilt a surface. We therefore use $\mathcal{E}_{\mathrm{reg}}$ to encourage local rigidity and cross-view geometric agreement, penalizing local shape and normal distortion, limiting excessive scale, shift, and depth changes, and encouraging agreement along shared rays of overlapping cube faces. Starting from unit scale and zero shift, we jointly optimize the corrections and pass the aligned depths to \initmodel. The appendix details the grid parameterization, regularizers, and optimization settings.

\subsection{\texorpdfstring{\initmodel: Feedforward Gaussian Initialization}{TerraInit: Feed-Forward Gaussian Initialization}}
\label{sec:ffgs}

We adapt the FFGS architecture of SplatAnything~\cite{yu2026splatanything}, which normalizes scene coordinates using the median Gaussian spacing.
\initmodel anchors Gaussian scales and orientations to local surface footprints computed from depth and camera intrinsics, providing a surface-aligned starting point for learned attribute prediction.

\paragraph{Footprint-based residual prediction.}
We back-project the supplied camera-$Z$ depths with the same camera model to set Gaussian centers in the reference frame of the first camera, $\pi_1$.
Each pixel's depth and camera intrinsics determine two tangent scales $S_{0,t_1}$ and $S_{0,t_2}$.
Inspired by 2DGS~\cite{huang2024gaussian}, we set the short-axis scale $S_{0,\perp}$ to a fraction of the smaller tangent scale and align this axis with the normal estimated by finite differences of the back-projected point map, defining the base orientation $R_0$.
Given the base standard deviations $\mathbf S_0$, \initmodel predicts a bounded log-scale residual $\Delta\mathbf S$ and relative rotation $\Delta R$:
\begin{equation}
 \mathbf S=\mathbf S_0\odot\exp(\Delta\mathbf S),
 \qquad R=R_0\,\Delta R,
 \label{eq:ffgs}
\end{equation}
where $\odot$ denotes elementwise multiplication.
\initmodel also predicts opacity and residuals to spherical harmonic coefficients initialized from source colors.

\paragraph{Training under imperfect depth.}
During training, a frozen WM2~\cite{liu2026worldmirror} predicts the depths that condition \initmodel and define the Gaussian centers, footprint scales, and normal frames used for rendering supervision.
Using predicted rather than ground-truth depths exposes the initializer to reconstruction errors, reducing the training--inference mismatch.
We optimize the multiview objective
\begin{equation}
 \mathcal L_{\mathrm{FFGS}}=\mathcal L_{\mathrm{MSE}}
       +\lambda_{\mathrm{lp}}\mathcal L_{\mathrm{LPIPS}}+\lambda_{\mathrm{flat}}\mathcal L_{\mathrm{GS\text{-}normal}}.
 \label{eq:ffgs_train}
\end{equation}
The normal/flatness term preserves surface-aligned Gaussian shapes while the rendering losses optimize appearance.
Only at inference do we apply \alignmodel and replace the raw WM2 predictions with its corrected depths, initializing $\mathcal G_0=\mathcal F_\phi(\mathcal P,\Pi,\{d'_i\})$.

\subsection{\texorpdfstring{\spotweld with \fixmodel}{3D Spot-Welding with TerraFix}}
\label{sec:refine}

Directly fitting generated novel views can expose Gaussians to conflicting cross-view supervision and wash out fine details.
As references for \fixmodel, however, these views still provide rich appearance cues and help preserve the intended visual style.
We therefore use generated views only as restoration references, supervising Gaussian updates exclusively with the restored renderings.

At each location, \spotweld restores six non-overlapping cubemap faces with \fixmodel, combining perspective restoration with panoramic coverage.
Consecutive Gaussian updates consolidate these details in 3D before renderings from the updated scene are restored at the next location, promoting consistency across locations.

\paragraph{Reference conditioned \fixmodel.}
Following Difix3D+~\cite{wu2025difix3d}, we train \fixmodel as a single-step, reference-conditioned DiT for restoring degraded Gaussian renderings.
We treat the degraded Gaussian render itself as a naturally corrupted input: its VAE latent enters the DiT directly at a fixed noise level $\sigma$, without adding random noise.
Let $I^{\mathrm{deg}}$, $I^{\mathrm{ref}}$, and $\alpha$ denote the degraded render, reference image, and rendered opacity, and let $z_d,z_r$ be the corresponding image latents.
The restoration operator $\widehat I=\mathcal T(I^{\mathrm{deg}},I^{\mathrm{ref}},\alpha)$ performs one update:
\begin{equation}
 \widehat I=\mathcal D_{\mathrm{skip}}\!\left[z_d-\sigma v(z_d,z_r,\alpha;\sigma)\right],
 \label{eq:restore_single}
\end{equation}
where $v$ is the DiT velocity predictor and $\mathcal D_{\mathrm{skip}}$ is the adapted VAE decoder with encoder skip connections.

With only one denoising step to remove artifacts and recover detail, the choice of perceptual supervision is central.
We design a combined objective against clean targets, pairing pixel-wise $\mathcal L_2$ with VGG-LPIPS and DINOv2 feature losses~\cite{oquab2024dinov2} to preserve both visual detail and feature-level scene content.
We include DINOv2 because we observe that it reduces some artifacts that arise when LPIPS is used as the sole perceptual loss.
We then continue training with an additional adversarial loss and use exponential moving average (EMA) weights for the final \fixmodel.

We combine real captures from DL3DV~\cite{ling2024dl3dv}, ScanNet++~\cite{yeshwanth2023scannetpp}, and denoised ScanNet~\cite{dai2017scannet} with synthetic rendered scenes to broaden scene diversity.
Offline training pairs use Gaussian reconstructions from sparse input frames or early optimization checkpoints, pairing their degraded renders with clean targets and reference images.
We further introduce online Gaussian perturbations, inspired by the degradation simulation strategies of~\cite{wang2026artifactworld}, to expose \fixmodel to a wider range of artifacts during training.

\paragraph{Sample, render, restore, and weld.}
Let $n\in\{1,\ldots,N\}$ index successive locations.
At location $n$, we render six non-overlapping cubemap faces from $\mathcal G_{n-1}$ with cameras $\pi_{n,f}$, $f\in\{1,\ldots,6\}$.
Each face provides RGB $I^{\mathrm{deg}}_{n,f}=\mathcal R(\mathcal G_{n-1},\pi_{n,f})$ and opacity $\alpha_{n,f}$, paired with a reference crop $I^{\mathrm{ref}}_{n,f}$ from generated inputs $\{P_i\}_{i=1}^{K}$.
Inputs supply only appearance references; each target is generated once:
\begin{equation}
 \widehat I_{n,f}=
       \mathcal T(I^{\mathrm{deg}}_{n,f},I^{\mathrm{ref}}_{n,f},\alpha_{n,f}),
 \label{eq:target}
\end{equation}
We assemble the six restored faces into a cubemap and resample a denser set of overlapping perspective views as the sole RGB targets for Gaussian fitting.
These views share the same restored cubemap, providing dense supervision without additional \fixmodel calls.
The restored cubemap remains fixed throughout the consecutive updates at location $n$, yielding $\mathcal G_n$ for rendering and restoration at the next location.
We begin the refinement with camera positions at input views, where initial renderings are better supported, and progressively expand to novel locations.

For an update at position $n$, let $\pi_n$ denote the sampled supervision cameras, omitting individual view indices for brevity. In \cref{eq:gen}, $\mathcal R_{\pi_n}$ denotes the current RGB renderings and $\widehat I_{\pi_n}$ denotes the corresponding targets resampled from this fixed restored cubemap.
Similarly, $\mathcal R_{\pi_n}^{\mathbf{D}}$ and $\mathcal R_{\pi_n}^{\mathbf{N}}$ contain the corresponding depth and normal renderings, with Gaussian normals defined by their shortest-axis directions.
We evaluate the image losses on corresponding perspective views and average over the sampled views.
The loss at position $n$ is
\begin{align}
 &\mathcal{L}_n=(1-\lambda_{\mathrm{ssim}})
    \|\mathcal R_{\pi_n}-\widehat I_{\pi_n}\|_1
 +\lambda_{\mathrm{ssim}}\mathcal L_{\mathrm{DSSIM}}\!\left(
    \mathcal R_{\pi_n},\widehat I_{\pi_n}\right) \nonumber\\
 &\quad+\lambda_p\mathcal L_{\mathrm{LPIPS}}\!\left(
    \mathcal R_{\pi_n},\widehat I_{\pi_n}\right)
 +\lambda_{\mathrm{nc}}\mathcal L_{\mathrm{nc}}\!\left(
    \mathcal R_{\pi_n}^{\mathbf{D}},\mathcal R_{\pi_n}^{\mathbf{N}}\right),
 \label{eq:gen}
\end{align}
where $\mathcal L_{\mathrm{DSSIM}}$ is one minus SSIM and LPIPS uses VGG features.
The normal-consistency term compares normals derived from $\mathcal R_{\pi_n}^{\mathbf{D}}$ with $\mathcal R_{\pi_n}^{\mathbf{N}}$, providing a geometric self-consistency constraint~\cite{huang2024gaussian}.
The appendix gives loss weights, restoration noise level, and refinement schedule.

\newcommand{\TerraWeldRepairAblationTable}{%
\begin{table}[t]
  \centering\footnotesize
  \caption{\textbf{Quantitative evaluation and loss ablations of \fixmodel.} Five single-step loss variants share initialization and training budgets. \fixmodel uses GAN continuation and EMA weights. Bold marks the best scene means.}
  \label{tab:difix_main_comparison}
  \setlength{\tabcolsep}{1.6pt}
  \renewcommand{\arraystretch}{1.08}
  \begin{tabular*}{\linewidth}{@{\extracolsep{\fill}}llrrr@{}}
    \toprule
    Method & Losses & PSNR$\uparrow$ & SSIM$\uparrow$ & LPIPS$\downarrow$ \\
    \midrule
    Official DiFix & LPIPS & 20.02 & 0.6109 & 0.3411 \\
    Flow matching (50-step) & -- & 19.34 & 0.5753 & 0.3337 \\
    \midrule
    Single-step & LPIPS & 22.22 & 0.6700 & 0.2640 \\
                & DINOv2 & \textbf{22.40} & \textbf{0.6789} & 0.2927 \\
                & DINOv3 & 22.21 & 0.6704 & 0.2938 \\
                & ConvNeXt & 22.24 & 0.6752 & 0.3088 \\
                & LPIPS+DINOv2 & 22.30 & 0.6716 & 0.2638 \\
    \midrule
    \textbf{\fixmodel{} (Ours)} & \begin{tabular}[c]{@{}l@{}}LPIPS+DINOv2\\+GAN\end{tabular} & 22.31 & 0.6621 & \textbf{0.2607} \\
    \bottomrule
  \end{tabular*}
\end{table}
}

\newcommand{\TerraWeldScheduleTable}{%
\begin{table}[t]
\centering\footnotesize
\caption{\textbf{Restored-target schedule ablation for \spotweld on 12 scenes.} Each schedule uses the same initialization and 620 Gaussian updates. \emph{Sets} gives the number of primary sets of restored targets generated per scene. PSNR and LPIPS are measured on validation views. Path IQA is mean CLIP-IQA+ along exploration paths.}
\label{tab:weld12}
\setlength{\tabcolsep}{1.5pt}
\begin{tabular*}{\linewidth}{@{\extracolsep{\fill}}lrrrr@{}}
\toprule
Schedule & Sets & PSNR$\uparrow$ & LPIPS$\downarrow$ & Path IQA$\uparrow$ \\
\midrule
\textbf{A. Online, 10 steps} & 62 & 19.829 & 0.2811 & 0.5874 \\
B. Refresh each step & 620 & 19.747 & 0.2846 & 0.5878 \\
\midrule
C. Bank, 10-step blocks & 62 & 19.948 & 0.2811 & 0.5791 \\
D. Bank, round-robin & 62 & 19.940 & 0.2793 & 0.5825 \\
\bottomrule
\end{tabular*}
\end{table}%
}

\section{Experiments}
\label{sec:exp}

\paragraph{Implementation details.}
We use camera-conditioned WM2~\cite{hyworld2026} for depth prediction and RoMa v2~\cite{edstedt2025romav2} for dense matching. \alignmodel optimizes a $64\times64$ patch grid for 300 Adam~\cite{kingma2015adam} steps. We train \initmodel for approximately 18k steps using AdamW~\cite{loshchilov2019decoupled}, with initial learning rates of $5\times10^{-6}$ for the pretrained encoder and $2\times10^{-4}$ for the Gaussian modules. We train \fixmodel from FLUX2-4B~\cite{bfl2026klein} for 10k steps with L2, LPIPS, and DINOv2 losses (batch 32, learning rate $10^{-4}$), then 10k adversarial steps (batch 32). All baseline comparisons and reconstruction ablations use this same GAN-trained model's EMA weights (decay $0.9995$), with single-step restoration at fixed $\sigma=0.4$. Per-scene Gaussian refinement uses a target budget of 6.5M Gaussians and 620 updates via eight NVIDIA RTX 4090 GPUs, reusing each location's restored targets for ten consecutive updates. The appendix gives additional settings.

\paragraph{Setup.}
\label{sec:setup}
We evaluate panoramic and perspective tracks on the same 50 scenes with the same starting views, covering 16 indoor and 34 outdoor scenes in styles ranging from photorealistic to painterly. Unless otherwise specified, all reconstruction experiments use this benchmark. In the \textit{panoramic track}, our internal panorama generation and panoramic NVS models produce 18 panoramas per scene; 12 are used for reconstruction training and six for validation, scoring six cube faces per validation center. Only the 12 reconstruction-training panoramas are eligible for \fixmodel reference selection. In the \textit{perspective track}, we generate novel views using the camera trajectories and WorldStereo~\cite{worldstereo2026} of the Hy-World 2.0 pipeline~\cite{hyworld2026}, splitting trajectories into reconstruction training and validation sets at a $2{:}1$ ratio.
We separately evaluate \fixmodel on 200 held-out degraded Gaussian renderings from DL3DV~\cite{ling2024dl3dv}, using captured images as clean restoration targets. All restoration-model comparisons and perceptual-loss ablations use it.

\paragraph{Metrics.}
We evaluate visual quality and aesthetics alongside agreement with generated validation views. The MUSIQ (KonIQ-10k weights)~\cite{ke2021musiq}, CLIP-IQA+ (RN50)~\cite{wang2023clipiqa}, and CLIP Aesthetic score complete renders for quality and visual appeal. PSNR, SSIM~\cite{wang2004ssim}, and AlexNet LPIPS~\cite{zhang2018perceptual} measure agreement with the generated references. For reconstruction metrics, we average cube faces within panoramas or frames within trajectories, then average within each scene and finally across scenes with equal scene weights.

\subsection{Results of World Construction and Exploration}
\label{sec:world_results}

\begin{figure*}[t]
\centering
\includegraphics[width=\textwidth]{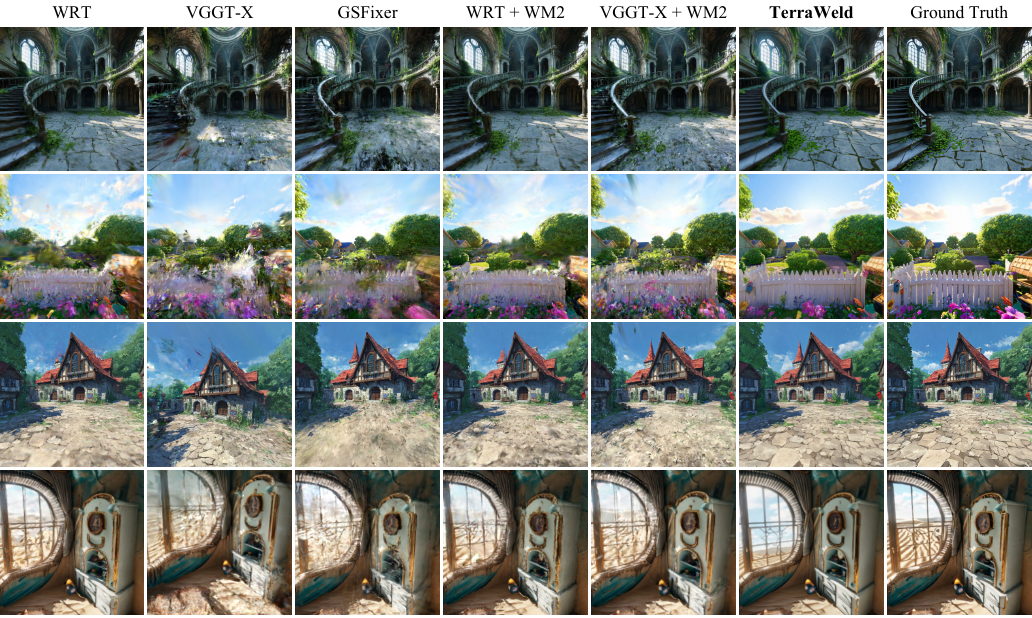}
\caption{\textbf{Qualitative comparison on the panoramic track.} All methods render the same validation cameras. The rightmost column shows the corresponding face of the generated validation panorama.}
\label{fig:baseline_heldout}
\end{figure*}

\paragraph{Panoramic reconstruction quality at validation views.}
We compare GSFixer~\cite{yin2025gsfixer}, World Reconstruction From Inconsistent Views (WRT)~\cite{hoellein2026world}, and VGGT-X~\cite{liu2025vggtx}. WRT and VGGT-X also run with the camera-conditioned WM2 depths used by \method, retaining their native reconstruction backends.
\method has the best scene means across the validation-view metrics (\cref{tab:baseline_heldout}). \Cref{fig:baseline_heldout} illustrates stair railings and roof tiles.

\begin{table*}[t]
\centering\footnotesize
\caption{\textbf{World construction and exploration on the panoramic track.} We score six validation panorama centers and three shared 10\,s paths per scene. +WM2 gives WRT and VGGT-X the camera-conditioned WorldMirror~2.0 initial depths used by \method. DROID and AEPE measure tracking reprojection and flow-cycle error, respectively. IQA and Aes.\ denote CLIP-IQA+ and CLIP Aesthetic. Bold marks the best scene means.}
\label{tab:baseline_heldout}
\setlength{\tabcolsep}{1.7pt}
\begin{tabular*}{\linewidth}{@{\extracolsep{\fill}}lrrrrrrrrrrr@{}}
\toprule
 & \multicolumn{6}{c}{Validation views} & \multicolumn{5}{c}{Exploration paths} \\
\cmidrule(lr){2-7}\cmidrule(l){8-12}
Method & PSNR$\uparrow$ & SSIM$\uparrow$ & LPIPS$\downarrow$ & MUSIQ$\uparrow$ & IQA$\uparrow$ & Aes.$\uparrow$ & DROID$\downarrow$ & AEPE$\downarrow$ & MUSIQ$\uparrow$ & IQA$\uparrow$ & Aes.$\uparrow$ \\
\midrule
WRT & 18.09 & 0.4847 & 0.4783 & 43.69 & 0.3545 & 5.023 & 0.500 & 2.782 & 47.45 & 0.3590 & 5.246 \\
VGGT-X & 12.92 & 0.3391 & 0.6777 & 36.84 & 0.3754 & 4.752 & 1.371 & 17.359 & 38.92 & 0.3936 & 4.922 \\
GSFixer & 18.79 & 0.5133 & 0.3900 & 49.60 & 0.3933 & 5.334 & 0.304 & 0.948 & 54.50 & 0.4386 & 5.681 \\
\midrule
WRT + WM2 & 18.39 & 0.4827 & 0.4415 & 45.69 & 0.3707 & 5.111 & 0.320 & 1.423 & 50.46 & 0.3865 & 5.358 \\
VGGT-X + WM2 & 18.93 & 0.4903 & 0.3926 & 48.31 & 0.4320 & 5.291 & 0.604 & 6.117 & 52.72 & 0.4781 & 5.621 \\
\midrule
\method & \textbf{21.04} & \textbf{0.5921} & \textbf{0.2674} & \textbf{55.70} & \textbf{0.5318} & \textbf{5.587} & \textbf{0.241} & \textbf{0.753} & \textbf{59.66} & \textbf{0.5713} & \textbf{5.850} \\
\bottomrule
\end{tabular*}
\end{table*}

\begin{figure}[t]
  \centering
  \includegraphics[width=\linewidth]{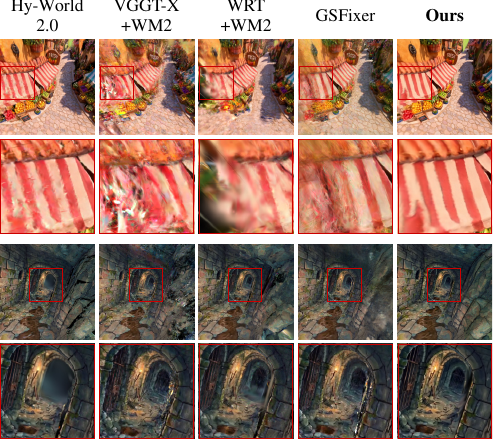}
  \caption{\textbf{Qualitative comparison of the perspective track.} All methods render the same extrapolated viewpoint within each scene. Crops beneath each image enlarge the red boxes. No reference images are available at these viewpoints.}
  \label{fig:hy21_extrapolation}
\end{figure}

\paragraph{Visual quality and consistency during exploration.}
We render shared traversal, branching, and revisit paths. Following WRT and WorldScore~\cite{hoellein2026world,duan2025worldscore}, we measure DROID reprojection error~\cite{teed2021droid} and SEA-RAFT cycle error~\cite{wang2024searaft}. \method has the highest mean visual-quality and aesthetic scores and the lowest mean errors (\cref{tab:baseline_heldout}).
At additional panorama centers shared across methods and selected before scoring, \method also has the highest mean CLIP-IQA+ and CLIP Aesthetic. The appendix reports these results and their breakdown by camera distance and position relative to the input-camera hull.
\paragraph{Reconstruction from perspective views.}
We further compare the methods on the Hy-World perspective track (\cref{tab:hy21_quality}). \method achieves higher mean MUSIQ and CLIP-IQA+ than the compared baselines at validation viewpoints and along exploration paths. \Cref{fig:hy21_extrapolation} shows clearer local structures and fewer artifacts in extrapolated views.

\begin{table}[t]
\centering\footnotesize
\caption{\textbf{World construction and exploration of the perspective track.} Results cover the same 50 scenes at $512\times512$. Exploration paths use shared trajectories offset laterally from input camera paths. IQA is CLIP-IQA+. Bold marks best scene means.}
\label{tab:hy21_quality}
\centering\footnotesize
\setlength{\tabcolsep}{1.7pt}
\begin{tabular*}{\linewidth}{@{\extracolsep{\fill}}lrrrr@{}}
\toprule
& \multicolumn{2}{c}{Validation views} & \multicolumn{2}{c}{Exploration paths} \\
\cmidrule(lr){2-3}\cmidrule(l){4-5}
Method & MUSIQ$\uparrow$ & IQA$\uparrow$ & MUSIQ$\uparrow$ & IQA$\uparrow$ \\
\midrule
Hy-World 2.0~\cite{hyworld2026} & 56.68 & 0.5215 & 58.16 & 0.5389 \\
VGGT-X + WM2 & 54.22 & 0.4796 & 58.64 & 0.5381 \\
WRT + WM2 & 53.65 & 0.4543 & 55.34 & 0.4825 \\
GSFixer & 58.63 & 0.5246 & 60.76 & 0.5481 \\
\midrule
\textbf{Ours} & \textbf{62.08} & \textbf{0.5752} & \textbf{63.12} & \textbf{0.5819} \\
\bottomrule
\end{tabular*}
\end{table}

\subsection{Ablation Studies}
\label{sec:ablation}
\label{sec:quant}
\label{sec:restoration}
\label{sec:independent_controls}

We jointly ablate \alignmodel and \initmodel with centers shared per depth setting and fixed \fixmodel and refinement settings. We vary depth-correction granularity and compare \initmodel with SplatAnything. We test \fixmodel's losses and downstream Gaussian refinement, then examine \spotweld's target refresh, reuse, and visitation order and compare against Difix3D+ and alternative update schedules.

\begin{table}[t]
\centering\footnotesize
\caption{\textbf{Quantitative ablation studies of \alignmodel and \initmodel.} All variants share the Gaussian and refinement budgets.}
\label{tab:init50}
\setlength{\tabcolsep}{1pt}
\begin{tabular*}{\linewidth}{@{\extracolsep{\fill}}lrrr@{}}
\toprule
Depth + init. & PSNR$\uparrow$ & SSIM$\uparrow$ & LPIPS$\downarrow$ \\
\midrule
Raw & 20.5987 & 0.5609 & 0.3351 \\
Raw + \initmodel & 20.6220 & 0.5699 & 0.2684 \\
\midrule
\alignmodel & 20.8048 & 0.5760 & 0.3249 \\
\alignmodel + \initmodel & \textbf{21.0350} & \textbf{0.5921} & \textbf{0.2674} \\
\bottomrule
\end{tabular*}
\end{table}

\begin{figure}[t]
  \centering
  \captionsetup{skip=3pt}
  \includegraphics[width=\linewidth]{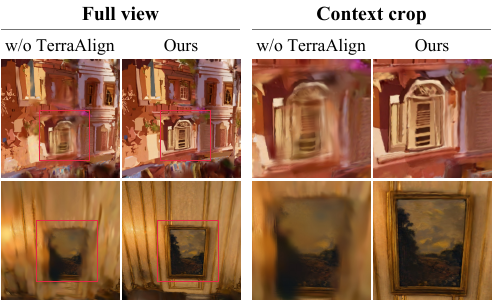}
  \caption{\textbf{Effect of \alignmodel on novel-view renderings.} We compare raw and aligned depths. Both variants use \initmodel and the same refinement procedure. Red boxes mark enlarged regions.}
  \label{fig:terraalign_main_selected}
\end{figure}

\paragraph{\alignmodel.}
With \initmodel fixed, alignment improves validation PSNR by $0.413$\,dB and SSIM by $0.0222$ (\cref{tab:init50}). The corresponding renderings show sharper window frames and painting outlines (\cref{fig:terraalign_main_selected}). We also vary the granularity of the depth correction (\cref{tab:main_depth_parameterization}). Per-pixel correction achieves the lowest fitted median, but its held-out P90 exceeds that of raw depth, so a closer fit need not generalize. The patch-wise parameterization gives the lowest held-out median in every scene.

\begin{table}[t]
  \centering\footnotesize
  \caption{\textbf{Depth alignment ablation for \alignmodel.} We report scene-mean 3D-gap percentiles relative to raw depth ($1 =$ unchanged). Held-out matches are excluded from depth fitting. All variants share the same matches, split, and optimization budget.}
  \label{tab:main_depth_parameterization}
  \setlength{\tabcolsep}{1pt}
\begin{tabular*}{\linewidth}{@{\extracolsep{\fill}}lrrr@{}}
\toprule
 & Fitted & \multicolumn{2}{c}{Held-out} \\
\cmidrule(lr){2-2}\cmidrule(l){3-4}
Inverse-depth correction & P50$\downarrow$ & P50$\downarrow$ & P90$\downarrow$ \\
\midrule
Scene scale & 0.9791 & 0.9793 & 0.9946 \\
Per-face scale & 0.8986 & 0.8985 & 0.9729 \\
Per-face scale + shift & 0.8833 & 0.8831 & 0.9583 \\
Patch scale & 0.5876 & 0.5936 & 0.8362 \\
Patch scale + shift (\alignmodel) & 0.5799 & \textbf{0.5860} & \textbf{0.8278} \\
Per-pixel scale + shift & \textbf{0.4146} & 0.9099 & 1.0414 \\
\bottomrule
\end{tabular*}

\end{table}

\newcommand{\TerraWeldInitializerAblationFigure}{%
\begin{figure}[t]
  \centering
  \captionsetup{skip=2pt}
  \includegraphics[width=\linewidth]{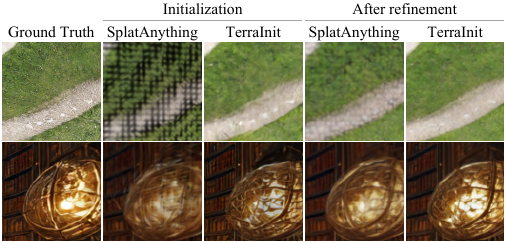}
  \caption{\textbf{Effect of \initmodel on initialization and refined detail.} Matched grass and library crops before and after refinement with the same aligned depths. Full comparisons are in the appendix.}
  \label{fig:initializer_comparison}
\end{figure}%
}
\newcommand{\TerraWeldRefinementAblationFigures}{%
\begin{figure}[t]
  \centering
  \captionsetup{skip=2pt}
  \includegraphics[width=\linewidth]{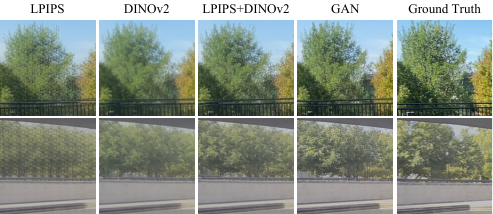}
  \caption{\textbf{Loss ablation of \fixmodel.} LPIPS alone causes artifacts; LPIPS+DINOv2 preserves quality, and GAN adds detail.}
  \label{fig:restoration_losses_full}
\end{figure}

\begin{figure*}[t]
\centering
\captionsetup{skip=2pt}
\begin{minipage}[t]{0.37\textwidth}
\vspace{0pt}
\centering
\includegraphics[width=\linewidth]{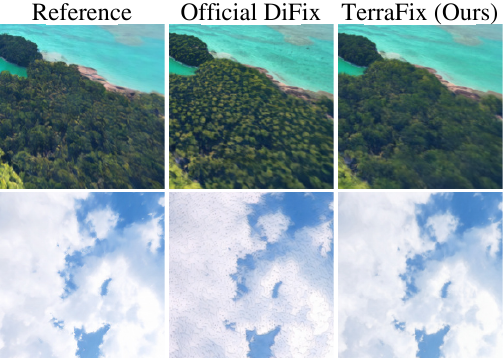}
\caption{\textbf{\fixmodel for Gaussian refinement.} Matched crops show fewer foliage and cloud artifacts than official DiFix.}
\label{fig:repair_model_3d_patterns}
\end{minipage}\hfill
\begin{minipage}[t]{0.61\textwidth}
\vspace{0pt}
\centering
\includegraphics[width=\linewidth]{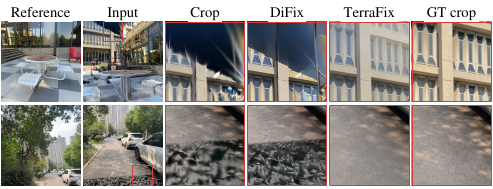}
\caption{\textbf{\fixmodel restores diverse Gaussian rendering artifacts.} Reference-conditioned restoration reduces broken window contours, blurred edges, and irregular ground textures. Matched crops show recovery of structure and texture across building surfaces and outdoor ground regions.}
\label{fig:restoration_fresh}
\end{minipage}
\par\vspace{5pt}
\includegraphics[width=\textwidth]{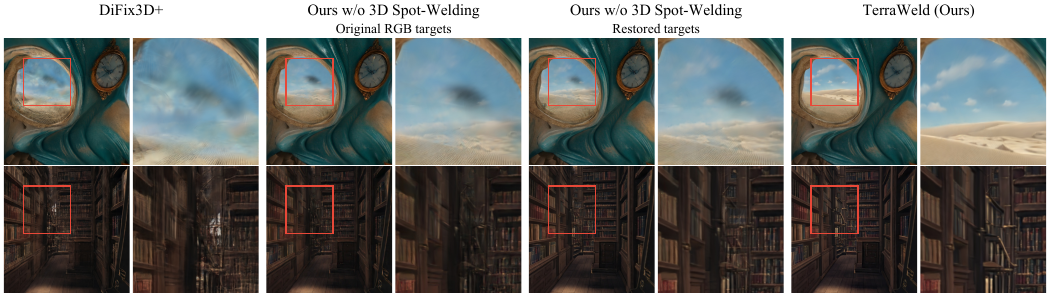}
\caption{\textbf{Effectiveness of \method refinement.} Middle columns replace \spotweld with a DiFix-style schedule, using original RGB or restored targets at input cameras. The last three columns share \fixmodel. \method reduces visible artifacts and ghosting.}
\label{fig:continuous_difix_main}
\end{figure*}%
}
\ifdefined\TerraWeldArxiv
  \TerraWeldInitializerAblationFigure
  \TerraWeldRefinementAblationFigures
\fi

\paragraph{\initmodel.}
Learned Gaussian attributes improve LPIPS over conventional initialization under both depth settings (\cref{tab:init50}). Combining \alignmodel with \initmodel gives the best PSNR, SSIM, and LPIPS. We further compare \initmodel with SplatAnything~\cite{yu2026splatanything} using the same aligned depths and cameras. \initmodel lowers full-image and nearfield LPIPS both before and after refinement, so its advantage persists through Gaussian optimization. \Cref{fig:initializer_comparison} shows the corresponding local details.

\ifdefined\TerraWeldArxiv\else
  \TerraWeldInitializerAblationFigure
\fi

\TerraWeldRepairAblationTable

\ifdefined\TerraWeldArxiv\else
  \TerraWeldRefinementAblationFigures
\fi

\paragraph{\fixmodel.}
On degraded Gaussian renderings from held-out DL3DV scenes, \fixmodel improves PSNR (\cref{tab:difix_main_comparison}). \Cref{fig:restoration_fresh} shows clearer window frames and fewer ground artifacts after restoration. To isolate the perceptual loss, we compare single-step variants with shared initialization, L2 loss, and training budget. DINOv2 gives the highest PSNR and SSIM, while LPIPS+DINOv2 and LPIPS alone give similar LPIPS. We choose LPIPS+DINOv2 because we observe that adding DINOv2 reduces some visible artifacts present with LPIPS as the sole perceptual loss. These variants outperform flow matching across the reported metrics. Our final \fixmodel uses GAN continuation with EMA weights and achieves the lowest LPIPS. \Cref{fig:restoration_losses_full} compares matched crops of the perceptual-loss variants and \fixmodel. \Cref{fig:repair_model_3d_patterns} shows \fixmodel's effect on Gaussian refinement.

\paragraph{3D Spot-Welding.}
We compare target-update schedules with the same initialization and refinement budget. Reusing targets lowers validation LPIPS compared with refreshing targets at every update. A fixed-bank round-robin schedule gives lower validation LPIPS than online reuse. Online reuse yields higher path CLIP-IQA+.
\Cref{fig:continuous_difix_main} compares \method with the Difix3D+ pipeline~\cite{wu2025difix3d} and two variants without \spotweld. These variants use \fixmodel with a DiFix-style schedule that interleaves input-view supervision and restored novel views. At input cameras, one variant uses original RGB targets and the other uses restored renderings. All four configurations use 620 Gaussian updates. The three \fixmodel configurations share initialization and the restoration-call budget. \method reduces visible artifacts and ghosting, illustrating its refinement strategy's effectiveness at these viewpoints.

\section{Conclusion}
\label{sec:conclusion}

\method builds persistent, explorable 3D Gaussian worlds from sparse synthesized panoramas through geometric coordination, depth-conditioned initialization, and reference-guided refinement. \alignmodel and \initmodel establish a coherent scaffold and surface-aware attributes, while \fixmodel and \spotweld consolidate restored detail through repeated local updates. This staged design supports direct rendering across viewpoints and revisits. Across our benchmark, \method achieves higher mean visual-quality and aesthetic scores and lower mean tracking and flow-cycle errors than the compared reconstruction baselines. Reusing restored targets reduces restoration calls while allowing consecutive updates to integrate details into the shared scene.

\paragraph{Limitations.}
With fixed poses, large pose errors or conflicting observations can leave artifacts, and \fixmodel may alter fine details its reference crop lacks.
Our benchmark uses one panoramic NVS generator and views near the observed region. Future work spans other generators, distant regions, and broader ground-truth geometry evaluation.

\ifdefined\TerraWeldArxiv\else\clearpage\fi
\section*{LLM Usage Statement}
We used GPT-6 Astra to assist with research code development and manuscript preparation, including drafting and revising code, technical descriptions, and English prose. The authors reviewed and verified all AI-assisted content, checked the implementation, citations, and experimental results, and take full responsibility for the accuracy, originality, and integrity of the final submission.

\FloatBarrier
{
    \small
    \bibliographystyle{ieeenat_fullname}
    \bibliography{main}
}

\ifdefined\withappendix
\clearpage
\appendix
\crefname{appendix}{Sec.}{Secs.}
\Crefname{appendix}{Section}{Sections}
\setcounter{page}{1}
\renewcommand{\thepage}{S\arabic{page}}
\setcounter{table}{0}
\renewcommand{\thetable}{S\arabic{table}}
\renewcommand{\theHtable}{S\arabic{table}}
\setcounter{figure}{0}
\renewcommand{\thefigure}{S\arabic{figure}}
\renewcommand{\theHfigure}{S\arabic{figure}}
\setcounter{equation}{0}
\renewcommand{\theequation}{S\arabic{equation}}
\renewcommand{\theHequation}{S\arabic{equation}}
\maketitlesupplementary
\raggedbottom

This supplement follows the organization of the main paper.
\Cref{sec:supp_protocol_efficiency} reports reconstruction time and describes the benchmark and baselines.
\Cref{sec:supp_impl} gives implementation details for \alignmodel, \initmodel, \fixmodel, and \spotweld.
\Cref{sec:supp_world_results} reports additional world-construction and exploration results.
\Cref{sec:supp_ablation_align,sec:supp_ablation_init,sec:supp_ablation_weld} provide the corresponding component ablations and geometry studies.
Citation numbers follow the accompanying bibliography.

\section{Runtime, Benchmark, and Baselines}
\label{sec:supp_protocol_efficiency}
This section expands the setup and metrics in main-paper \cref{sec:exp}, specifying the timing protocol, shared inputs, evaluation cameras, and baseline configurations.

\label{sec:supp_reconstruction_baselines}
\subsection{Runtime and Computational Cost}
\label{sec:supp_efficiency}

\paragraph{Optimized runtime on RTX 4090.}
On NVIDIA RTX 4090 GPUs, our optimized \method implementation takes 145.23~s per scene for initial scene construction with \alignmodel and \initmodel, followed by 172.09~s for scene refinement with \fixmodel and \spotweld. Together the two stages take 317.32~s (5.29~min) per scene.

\paragraph{Cross-method runtime comparison on H20.}
\Cref{tab:reconstruction_cost50} reports runtime on the same 50 panorama scenes using NVIDIA H20 GPUs and each method's native GPU allocation and update budget. In these runs, \method averages 159.70~s for scene construction and 266.83~s for refinement, totaling 426.53~s (7.11~min) per scene. We sum wall times for recorded, successful reconstruction stages. Upstream view synthesis, shared service startup, queueing, failed attempts, and separate evaluation are excluded. For each WM2 variant we count the full WM2 inference time and exclude calibration and cache writes.

\begin{table}[t]
\centering\footnotesize
\caption{\textbf{Reconstruction time on NVIDIA H20 GPUs.} Mean and median are minutes per scene. GPU-h sums allocated GPU-hours over all 50 scenes. For WM2 variants, 8/1 denotes eight prediction GPUs and one adapter/reconstruction GPU.}
\label{tab:reconstruction_cost50}
\setlength{\tabcolsep}{2pt}
\begin{tabular*}{\linewidth}{@{\extracolsep{\fill}}lrrrr@{}}
\toprule
Method & GPUs & Mean & Median & GPU-h \\
\midrule
\method & 8 & 7.11 & 7.08 & 47.39 \\
GSFixer & 1 & 179.71 & 179.69 & 149.75 \\
WRT & 1 & 312.02 & 295.57 & 260.02 \\
VGGT-X & 1 & 40.49 & 32.74 & 33.74 \\
\midrule
WRT + WM2 & 8/1 & 254.01 & 254.84 & 212.18 \\
VGGT-X + WM2 & 8/1 & 27.43 & 26.45 & 23.36 \\
\bottomrule
\end{tabular*}
\end{table}

\subsection{Benchmark, Splits, and Metrics}
\label{sec:supp_benchmark_protocol}

\paragraph{Benchmark scenes and panoramic generation.}
The 50 benchmark scenes span enclosed interiors, urban streets and open landscapes, with visual challenges such as low-texture snow, dim interiors and reflective water. Their visual styles include photorealism, anime, 3D cartoon, fantasy and painterly illustration. The benchmark protocol specifies no numerical cutoff for cross-view consistency.
The 50 starting panoramas comprise 10 rendered in Unreal Engine, 10 from Marble~\cite{worldlabs2026marble11}, and 30 generated by HY-Pano~2.0, the panorama-generation component of HY-World~2.0~\cite{hyworld2026}. These source panoramas are fixed before reconstruction. Starting from the same source panoramas, we use one internal panoramic NVS model for all scenes. Given the planned camera poses, it jointly generates 18 panoramas at $2880\times1440$ along three or four routes per scene, using eight inference steps.

\paragraph{Panoramic view split and reference isolation.}
After generation, we use only the camera poses and route geometry to split each scene by panorama center. The route origin and endpoints are among the 12 reconstruction inputs, and the six held-out centers are distributed along the routes. We reserve their RGB for evaluation. The reference pool for \fixmodel comprises only these 12 reconstruction inputs and their derived crops. All methods render the same 1,800 held-out cube faces at $512\times512$ with a black background. We average face scores within centers and center scores within scenes. These scores measure agreement with this generator at other viewpoints within and near the observed region.

\paragraph{Exploration paths and temporal diagnostics.}
All methods use the same three routes per scene with common intrinsics and poses. In \cref{tab:baseline_heldout}, \method evaluates the same 50 reconstructed models as the \fixmodel row in \cref{tab:repair_model_3d50}, rendering 150 clips and 15,000 scored frames across the shared routes. The 1,800 held-out faces are also rerendered for CLIP-IQA+ and aesthetic scoring. CLIP Aesthetic uses the LAION aesthetic predictor with CLIP ViT-L/14 features (\texttt{laion\_aes} in PyIQA), applied to the full frame with the model's standard preprocessing. We average frames within paths, paths within scenes, then scenes equally, retaining the original metric implementations and weights. \Cref{tab:baseline_heldout} reports raw DROID and SEA-RAFT cycle errors~\cite{teed2021droid,wang2024searaft}. Tracking coverage and route-level error distributions affect these diagnostics.

\paragraph{Perspective-track setup.}
For the perspective track, we follow the open-source configuration of Hy-World 2.0~\cite{hyworld2026}, using its camera trajectories and WorldStereo~\cite{worldstereo2026} to generate novel views. The 50 scenes and starting views match the panoramic track. As in the main paper, we split the trajectories into reconstruction-training and validation sets at a $2{:}1$ ratio.

\subsection{Baseline Configurations}
\label{sec:supp_baseline_configs}

\paragraph{Compared reconstruction methods.}
GSFixer~\cite{yin2025gsfixer} initializes from sparse SfM points and runs its native 30k-step Gaussian optimization with video-based restoration. WRT~\cite{hoellein2026world} uses its DA3 geometry predictor, non-rigid alignment and 15k-step 2D Gaussian optimization. VGGT-X~\cite{liu2025vggtx} uses its native geometry and alignment followed by 30k-step 3D Gaussian and camera optimization. The WRT + WM2 and VGGT-X + WM2 baselines use the same camera-conditioned predictions from public WM2 and a common depth-scale calibration. They retain the WRT and VGGT-X backends, respectively. The latter optimizes individual cameras. \method uses WM2 to predict initial depths from the input views and cameras, then applies \alignmodel and \initmodel. Its main reconstruction and the four depth and initialization combinations in \cref{tab:init50} use a target budget of 6.5M Gaussians and 620 updates. The four depth and initialization conditions use \fixmodel. The combined condition uses the same 50 reconstructions as the main benchmark.

\section{Implementation Details of TerraWeld}
\label{sec:supp_impl}
We supplement the method in main-paper \cref{sec:method} with the parameterizations, training settings, and inference configuration of its four components.

\label{sec:supp_story_implementation}
\subsection{TerraAlign: Patch-wise Depth Alignment}
\label{sec:supp_impl_align}

\paragraph{Depth convention.}
\alignmodel and \initmodel both use camera-$Z$ depths. For homogeneous pixel $\tilde{\mathbf u}=(u_x,u_y,1)^\top$, the camera ray $\mathbf q_i(\mathbf u)=\mathbf K_i^{-1}\tilde{\mathbf u}$ has third component one. The camera-space point is $d_i(\mathbf u)\mathbf q_i(\mathbf u)$, and its radial distance is $\ell_i(\mathbf u)=d_i(\mathbf u)\|\mathbf q_i(\mathbf u)\|_2$. A radial reference converts to camera-$Z$ depth via $d_i=\ell_i/\|\mathbf q_i\|_2$; corrected depths $d'_i$ pass directly from \alignmodel to \initmodel.

\paragraph{Optimization and regularizers.}
We initialize scales to one and shifts to zero, then run 300 Adam updates with a $G\times G$ patch grid and $G=64$, without early stopping. Adam uses $(\beta_1,\beta_2)=(0.9,0.9)$ and $\epsilon=10^{-8}$; the learning rate follows a cosine schedule from $3\times10^{-3}$ to $3\times10^{-5}$.
We parameterize the patch-center scales and shifts in \cref{eq:depth} using grids of log-scales $A_i$ and dimensionless shifts $B_i$: $s_{i,p}=\exp(A_{i,p})$ and $b_{i,p}=\bar q_{i,p}B_{i,p}$, where $\bar q_{i,p}$ is a fixed reference inverse camera-$Z$ depth for patch $p$. With cell-centered bilinear interpolation $\mathcal B_{\mathbf u}$, the per-pixel fields are
\begin{equation}
 s_i(\mathbf u)=\mathcal B_{\mathbf u}[\exp(A_i)],
 \qquad b_i(\mathbf u)=\mathcal B_{\mathbf u}[\bar q_i B_i].
\end{equation}
The optimizer holds a raw shift $\widetilde B_i$ with $B_i=0.3\widetilde B_i$, giving the dimensionless shift a step size 0.3 times that of the log-scale. After each update, we project the patch parameters to $|A_{i,p}|\leq0.15$ and $|B_{i,p}|\leq0.2$. In \cref{eq:depth_alignment}, we set $w_m=0$ for correspondences held out of the fit and include them in the count $|\mathcal M|$.

The regularizer promotes local rigidity and global geometric consistency through six penalties,
\begin{align}
 \mathcal{E}_{\mathrm{reg}}={}&\lambda_a E_a+\lambda_b E_b+\lambda_m E_{\mathrm{move}}
       \nonumber\\
    &+\lambda_s E_{\mathrm{shape}}+\lambda_n E_{\mathrm{normal}}+\lambda_e E_{\mathrm{seam}}.
 \label{eq:align_total}
\end{align}
$E_a$ and $E_b$ penalize log-scale and effective shift. $E_{\mathrm{move}}$ applies a Huber penalty to the camera-$Z$ depth displacement $|d'_i-d_i|$. The shape term penalizes unequal deformation along the viewing ray and tangent directions,
\begin{equation}
 E_{\mathrm{shape}}=\left\langle\rho_{\delta_s}\!\left(
 \left|\log\frac{s_i(\mathbf u)d'_i(\mathbf u)}{d_i(\mathbf u)}\right|\right)\right\rangle_{i,\mathbf u},
 \label{eq:shape}
\end{equation}
averaged over the evaluated pixels. We set $(\lambda_a,\lambda_b,\lambda_m,\lambda_s,\lambda_n,\lambda_e)=(3,30,0.03,3,1,1)$. The Huber convention is $\rho_\delta(r)=r^2/(2\delta)$ for $|r|\leq\delta$ and $|r|-\delta/2$ otherwise. The correspondence, movement, and seam terms use $\delta=0.05$ in the input depth-coordinate units; the dimensionless shape term uses $\delta_s=0.05$. Movement and shape are sampled on a $128\times128$ lattice per face, and seam sampling also uses a 128-point lattice along each axis.

The normal term averages the squared angular excess $\max(\theta-4^\circ,0)^2$, with angles evaluated in radians, over all views. Normals use an 8-pixel sampling stride and stencil half-widths of 1 and 4 lattice units, weighted by 0.4 and 0.6. The depth-edge attenuation uses a log-depth jump scale of 0.05. For rays shared by overlapping cube faces, the seam term penalizes the distance between the 3D points back-projected from each face's camera-$Z$ depth. We disable optional depth contraction.

\paragraph{View-pair screening and correspondence filtering.}
We first reject face pairs whose camera frustums cannot share content. For the remaining pairs, we back-project a sparse pixel lattice using the initial depth and retain a pair only if enough valid points project inside the other image in at least one direction. This is a projected-overlap test rather than an occlusion test. RoMa runs only on retained unordered pairs, with one call providing both matching directions. We sample its matches on a $256\times256$ lattice per face, require RoMa overlap confidence of at least 0.05, and reject correspondences with a round-trip error above 32 pixels or a ray separation above 0.10 times their triangulated depth. The $O(K)$ matcher-call count assumes bounded overlap per view; the candidate-screening stage still has an $O(K^2)$ worst-case pair count.

\subsection{TerraInit: Gaussian Initialization}
\label{sec:supp_impl_init}

\paragraph{Architecture and training under predicted depth.}
\initmodel uses an adapted WorldMirror 2.0 encoder~\cite{liu2026worldmirror,hyworld2026} and a DPT Gaussian decoder~\cite{ranftl2021dpt}.
We optimize the DPT Gaussian head and Gaussian renderer together with the image feature extractor and all 24 within-view and 24 cross-view attention blocks (indices 0--23 in each branch). Conditioning embeddings and special tokens are frozen, as is the separate geometry teacher.
Training uses raw depth predictions from a frozen WorldMirror 2.0 together with supplied cameras; these depths condition the Gaussian predictor and determine its base centers, scales, and orientations. \alignmodel is used only at inference, and training uses no ground-truth depth conditioning.
Gaussian means are depth-back-projections with no learned center offset.
The student learns the remaining attributes through \cref{eq:ffgs_train}.

We train on 17 sources from a mixture of captured and rendered multiview datasets. The relative source sampling weights are 4 each for Hypersim, UEPano720LongerOut, and UnReal4K; 3 each for OmniGame, GTASfM, and MegaDepth-X; 2 each for ScanNet++ (DSLR-only) and Matterport3D; and 1 each for OmniObject3D, Rawmantic, MatrixCity, ScanNet++ (DSLR and iPhone), ARKitScenes, Taskonomy, TartanGround, MapFree, and BlendedMVS. These weights sum to 34 and are normalized to obtain the source sampling probabilities; they specify sampling frequency, not dataset size.
Source counts and maximum long-side resolution are sampled jointly: 4--10 sources at 1024, 11--20 at 756, or 21--32 at 504, with sizes aligned down to multiples of 16.
Two additional target views are sampled; rendering supervision uses two sampled sources and both targets.
Training uses AdamW with initial learning rates $5\times10^{-6}$ for the pretrained encoder and $2\times10^{-4}$ for new Gaussian modules, weight decays 0.05 and 0.1, $(\beta_1,\beta_2)=(0.9,0.95)$, $\epsilon=10^{-8}$, and 32 distributed GPU processes with BF16.
We trained \initmodel for approximately 18k optimizer steps.

The training loss in \cref{eq:ffgs_train} uses rendering MSE with unit weight, VGG-LPIPS with $\lambda_{\mathrm{lp}}=0.5$, and a per-Gaussian normal/flatness term with $\lambda_{\mathrm{flat}}=0.5$.
This term is distinct from the refinement loss in \cref{eq:gen}, which compares surface normals derived from rendered depth with a normal map rendered from Gaussian shortest-axis directions.
Assessing predicted-depth training would require a matched comparison with ground-truth depth conditioning.

\paragraph{Tangent footprints and attribute residuals.}
We compute footprints on the Gaussian grid, using its rescaled intrinsics. For one cell, let $d$ be its camera-$Z$ depth, $\mathbf q=\mathbf K^{-1}(u,v,1)^\top$ its ray, and $\mathbf p=d\mathbf q$ its back-projected point. We apply a $9\times9$ box filter to the point map with replicated padding, then normalize the cross product of its horizontal and vertical central differences to obtain a normal $\mathbf n$. Invalid normals use $(0,0,1)^\top$. We orient $\mathbf n$ so that $\mathbf n^\top\mathbf q\geq0$. With $c_{\min}=0.15$, define $\nu=\max(\mathbf n^\top\mathbf q,c_{\min}\|\mathbf q\|_2)$ and $\mathbf e_u=(1/f_x,0,0)^\top$, $\mathbf e_v=(0,1/f_y,0)^\top$, where $f_x,f_y$ are the Gaussian-grid focal lengths. The tangent Jacobian $J=[\mathbf j_u\ \mathbf j_v]$ has columns
\begin{equation}
 \mathbf j_a=d\left(\mathbf e_a-\frac{\mathbf n^\top\mathbf e_a}{\nu}\mathbf q\right),
 \qquad a\in\{u,v\}.
 \label{eq:supp_footprint_jacobian}
\end{equation}
Let $\lambda_+\geq\lambda_-\geq0$ be the eigenvalues of $J^\top J$, clamped at zero. The base scales in \cref{eq:ffgs} are
\begin{equation}
\begin{aligned}
 S_{0,t_1}&=\min\!\left(\sqrt{\lambda_+},\frac{\sqrt{\lambda_-}}{c_{\min}}\right),\\
 S_{0,t_2}&=\sqrt{\lambda_-},\qquad
 S_{0,\perp}=0.25\min(S_{0,t_1},S_{0,t_2}).
\end{aligned}
 \label{eq:supp_footprint_scales}
\end{equation}
Base scales have a numerical floor of $10^{-12}$. The explicit aspect-ratio cap bounds $S_{0,t_1}/S_{0,t_2}$ by $1/0.15$. Lifting the principal eigenvector through $J$ gives the first axis. The normalized cross product $\mathbf j_u\times\mathbf j_v$ gives the third axis, and their cross product gives the second axis. The horizontal tangent supplies the first axis when the eigenvalues coincide. Transforming these axes to the common scene frame defines $R_0$.

For raw network outputs $\mathbf z_s\in\mathbb R^3$, we use $\Delta\mathbf S=2\tanh(\mathbf z_s)$ elementwise. Each log-scale residual is therefore bounded within $(-2,2)$, giving multiplicative scale factors between $e^{-2}$ and $e^2$ before the final standard-deviation cap of 0.3 in normalized scene coordinates. The rotation head predicts a four-component quaternion in $(w,x,y,z)$ order, normalized by its $\ell_2$ norm with numerical stabilizer $10^{-8}$. Its rotation matrix is $\Delta R$ in $R=R_0\Delta R$. The depth-derived base scales and orientation are detached during training.

\paragraph{Gaussian normal and flatness loss.}
Let $s_{g,k}$ and $\mathbf a_{g,k}$ be Gaussian $g$'s scale and unit principal axis $k$, with each axis expressed in its source-camera frame. Let $\mathbf n_g^*$ be the unit supervision normal at the corresponding source pixel. The training data supply these normals, which are gathered onto the Gaussian grid. The loss in \cref{eq:ffgs_train} is
\begin{align}
 \ell_g&=\frac{\sum_{k=1}^{3}s_{g,k}^2(\mathbf a_{g,k}^{\top}\mathbf n_g^*)^2}
 {\sum_{k=1}^{3}s_{g,k}^2+\epsilon},\\
 \mathcal L_{\mathrm{GS\text{-}normal}}
 &=\frac{\sum_g w_g\ell_g}{\sum_g w_g+\epsilon},
 \qquad \epsilon=10^{-6}.
 \label{eq:supp_gaussian_normal}
\end{align}
The weight $w_g$ is the Gaussian opacity multiplied by its valid-normal and retained-Gaussian masks. A sample with no valid supervision contributes zero. This normalized variance along the supervision normal provides joint orientation and flatness supervision, with gradients through scales, rotations, and opacity weights. Squared projections make the loss invariant to the sign of the supervision normal.

\paragraph{View sampling.}
We choose each of the three resolution tiers with equal probability and sample the source-view count uniformly within that tier. Image sizes retain the source aspect ratio, respect native-resolution limits, and are aligned to the patch grid.

\paragraph{Inference depth handoff and initialization post-processing.}
At inference, \alignmodel-corrected camera-$Z$ depths directly replace the raw WorldMirror 2.0 camera-$Z$ predictions used during training.
The supplied-depth override passes these coordinated estimates directly to the student; it does not expose test geometry to reconstruction.
The Gaussian grid ratio is chosen within $[0.4,0.6]$ under a 6.5M Gaussian budget including the sky representation.
The scale cap uses KNN with $k=10$ and area multiplier 3; pruning combines visibility share below 0.2 with opacity below $10/255$ using an AND rule.
These postprocessing steps are applied once, before the shared initialization is passed to refinement controls.

\subsection{TerraFix: Single-Step Rendering Restoration}
\label{sec:supp_impl_fix}

\label{sec:supp_restoration}
\paragraph{Architecture and trainable modules.}
We initialize \fixmodel{} from the four-step FLUX2-4B model and use a fixed noise level $\sigma=0.4$ for single-step restoration. Trainable parameters comprise rank-64 transformer LoRA, the opacity encoder, rank-16 VAE decoder LoRA, and encoder-to-decoder skip projections. Training uses a global batch of 32, sampling offline DL3DV, online real, and synthetic pairs with probabilities $0.5$, $0.2$, and $0.3$. The model takes a reference image and rendered opacity alongside the degraded RGB input.

\paragraph{Training-pair construction and data sources.}
Our offline data construction adapts the reconstruction-based degradation strategies of Difix3D+~\cite{wu2025difix3d} and ArtiFixer~\cite{delutio2026artifixer}, implemented with gsplat.
For DL3DV~\cite{ling2024dl3dv}, we build degraded Gaussian reconstructions using temporal-stride view subsampling, farthest-point sampling within a camera-trajectory half, or checkpoints from incomplete optimization.
Rendering these reconstructions at a target camera produces the degraded input; the captured image at that camera supplies the clean target, and a clean image from another source camera provides reference conditioning.
The online-real branch uses reconstructed scenes from DL3DV, ScanNet++~\cite{yeshwanth2023scannetpp}, and denoised ScanNet~\cite{dai2017scannet}.
During training, Gaussian-space perturbations introduce missing regions, occlusion-boundary defects, cracks, scale changes, and color outliers; an additional render-space aliasing augmentation leaves the Gaussian scene unchanged.
Captured target and reference images remain paired with the corresponding cameras; ScanNet++ fisheye images are rectified to the pinhole cameras used for reconstruction.
The synthetic branch includes UE panoramic scenes, UE rotation sequences, and MVS-Synth, complementing the real captures. The UE panoramic scenes and rotation sequences use RGB images rendered directly in Unreal Engine.

\paragraph{Online perturbation distribution.}
Within the online-real branch, the scene-source probabilities are 0.50 for DL3DV, 0.35 for ScanNet++, and 0.15 for denoised ScanNet. We select one perturbation family according to \cref{tab:supp_online_perturbations}. Where two severity levels are listed, they are selected with equal probability. Integer counts and continuous parameters are sampled uniformly within their respective ranges. Consecutive training views of a scene share its perturbed Gaussians; a new scene visit samples a fresh perturbation seed.
For region-growth, occlusion-boundary, and crack masks, we delete the selected Gaussians with probability 0.25. With probability 0.75, their colors are set to black and opacity to $254/255$; the conditioning opacity marks this content as missing. Aliasing is applied during rasterization, using nearest-neighbor upsampling of a lower-resolution render within sampled rectangles.

\begin{table*}[t]
 \centering\small
 \caption{\textbf{Online training perturbations for \fixmodel.} Probabilities are conditional on the online-real branch, which supplies 20\% of training pairs. $R$ is the 95th percentile of Gaussian-center distances from their centroid, $D$ is the median distance from a region seed to the scene cameras, and $z$ is the local rendered camera-$Z$ depth. M and H denote medium and hard severity.}
 \label{tab:supp_online_perturbations}
 \begin{tabular*}{\textwidth}{@{\extracolsep{\fill}}p{0.19\textwidth}rp{0.66\textwidth}@{}}
  \toprule
  Perturbation & Probability & Sampled severity and magnitude \\
  \midrule
  Region-growth holes & 0.30 & M uses 2--4 regions, radius $[0.14,0.22]D$, growth skip probability 0.05. H uses 3--6 regions, radius $[0.22,0.35]D$, skip probability 0.10. \\
  Occlusion-boundary holes & 0.25 & M uses 4--8 probe views, 2--5 regions per view, radius $0.11z$, depth-gradient quantile 0.90. H uses 6--12 probe views, 3--8 regions per view, radius $0.15z$, quantile 0.85. \\
  Surface cracks & 0.15 & M uses 4--7 crack groups, 4--6 parallel segments, half-width $[0.0014,0.0022]R$, length $[0.30,0.60]R$. H uses 6--10 groups, 5--8 parallel segments, half-width $[0.0030,0.0050]R$, length $[0.35,0.70]R$. Segment spacing is $[0.006,0.018]R$. \\
  Scale shrinkage & 0.15 & All Gaussian scales are multiplied by $e^{-0.25}$ or $e^{-0.50}$ with equal probability. \\
  Color outliers & 0.10 & Each Gaussian is selected with probability 0.10. Independent zero-mean Gaussian noise (std.\ 0.71) is added to its three degree-zero spherical-harmonic coefficients. \\
  Aliasing & 0.05 & Rasterize at $1/6$ of the native width and height. Replace 2--5 rectangles whose widths and heights are independently sampled within $[0.12,0.35]$ of the image dimensions. \\
  \bottomrule
 \end{tabular*}
\end{table*}

\paragraph{Perceptual objectives.}
The five single-step loss variants in \cref{tab:difix_main_comparison} share the above initialization, train for 10k updates each, and are evaluated using raw weights. Each uses pixel-space MSE ($\mathcal L_2$) and the listed perceptual objective; LPIPS uses VGG features. DINOv2 compares normalized patch features from blocks 5/7/9 at $518^2$, including when combined with LPIPS; this loss backbone is distinct from \initmodel's image encoder. DINOv3~\cite{simeoni2025dinov3} and ConvNeXt losses use $1024^2$ inputs. The LPIPS+DINOv2 variant uses \cref{eq:supp_restoration_objective} with $\gamma_u=0$.

\paragraph{GAN continuation.}
The final \fixmodel{} continues the LPIPS+DINOv2 checkpoint for a further 10k updates with adversarial loss. All baseline comparisons and reconstruction ablations use its EMA weights after 20k total updates.

\paragraph{Discriminator and adversarial objective.}
We use a frozen OpenCLIP ConvNeXt-Base visual backbone (\texttt{convnext\_base\_w}, pretrained with \texttt{laion2b\_s13b\_b82k\_augreg}) and train four prediction heads. Three heads operate on spatial features with 256, 512, and 1024 channels. Each applies a $3\times3$ binomial blur, a spectral-normalized $3\times3$ stride-2 convolution to 256 channels, LeakyReLU with slope 0.2, another binomial blur, and a spectral-normalized $1\times1$ stride-2 convolution to one logit channel. The fourth head maps the 640-dimensional pooled visual embedding through spectral-normalized linear layers of widths $640\rightarrow256\rightarrow1$, with LeakyReLU between them. The backbone remains frozen while gradients pass through it to the restoration model. Real and restored images receive matched crops at the configured $1024^2$ training size.

Let $D_h$ denote the logits from head $h$, $y$ a clean target, and $\hat y$ its restored counterpart. Define $\mathcal B(z,t)$ as binary cross-entropy with logits, averaged over batch and spatial entries, with target $t$. We use
\begin{align}
 \mathcal L_{\mathrm{adv}}&=\sum_{h=1}^{4}\mathcal B(D_h(\hat y),0.8),\\
 \mathcal L_D&=\sum_{h=1}^{4}\bigl[\mathcal B(D_h(y),0.8)
  +\mathcal B(D_h(\operatorname{sg}(\hat y)),0)\bigr],
 \label{eq:supp_gan_losses}
\end{align}
where $\operatorname{sg}$ stops gradients. Both the real discriminator label and the restoration model's adversarial target use label smoothing to 0.8. The four head losses are summed. Each training iteration takes one restoration-model update and one discriminator-head update.

\paragraph{Learning rates and warmup.}
The transformer/opacity parameters and trainable VAE/skip parameters use separate AdamW optimizers with learning rate $10^{-4}$, $(\beta_1,\beta_2)=(0.9,0.999)$, $\epsilon=10^{-8}$, and weight decay $10^{-4}$. Their learning rates increase linearly from zero over the first 100 updates and then remain constant. The adversarial continuation restores the optimizer and learning-rate scheduler states from update 10k. Discriminator heads use AdamW at a constant $10^{-5}$ with the same betas, epsilon, and weight decay. Gradient norms are clipped to 1.0 separately for the transformer/opacity parameters, the VAE/skip parameters, and discriminator heads.

During adversarial continuation, the restoration objective is
\begin{equation}
 \mathcal L_2+0.5\mathcal L_{\mathrm{LPIPS}}
 +20\mathcal L_{\mathrm{DINO}}+\gamma_u\mathcal L_{\mathrm{adv}},
 \label{eq:supp_restoration_objective}
\end{equation}
where $u=0,1,\ldots$ counts completed adversarial updates and $\gamma_u=0.1\min(1,(u+1)/200)$; the other loss weights remain constant. The effective EMA decay is $\min(0.9995,(1+n)/(5+n))$, where $n$ counts previous EMA updates. \Cref{sec:supp_repair_3d50} describes the evaluation of these restoration models.

\subsection{3D Spot-Welding: Scene Refinement}
\label{sec:supp_impl_weld}

\paragraph{Candidate location sampling and reference selection.}
We randomly sample the 50 additional locations within the scene, excluding positions inside objects or too close to surfaces. Each rendering uses the input reference with greatest overlap after accounting for occlusion, cropped to match the rendering's field of view and resolution.

\paragraph{Refinement schedule and loss weights.}
The main comparison and controlled initialization study (\cref{tab:init50}) use 12 input and 50 additional centers, ten updates per center (620 total), fixed topology, and degree-zero spherical harmonics, targeting 6.5M Gaussians. In \cref{eq:gen}, $(\lambda_{\mathrm{ssim}},\lambda_p,\lambda_{\mathrm{nc}})=(0.2,1,0.1)$.
After 120 updates, we build and freeze an input-center bank of restored cubemaps. Subsequent batches sample six perspective views resampled from the current restored cubemap and two from the bank, with equal per-view loss weights.

\section{Additional Experimental Results}
\label{sec:supp_world_results}
We extend the world-construction and exploration comparisons in main-paper \cref{sec:world_results} with spatial breakdowns, additional cameras, native-resolution scores, and a second panoramic view generator.

\subsection{Results by Camera Hull and Distance}
\label{sec:supp_hull_distance}

\paragraph{Spatial distribution of evaluation cameras.}
\Cref{tab:heldout_hull} reports PSNR and LPIPS by position relative to the input-camera hull. The held-out and additional-view analyses below use the same final \method models as \cref{tab:baseline_heldout}. For \cref{fig:heldout_camera_distance}, we normalize distance to the nearest input camera by the median nearest-neighbor spacing among distinct input centers in each scene.

\begin{table}[t]
\centering\footnotesize
\caption{\textbf{Held-out image metrics inside and outside the input-camera hull.} We average the six faces at each center, then the centers in each scene, giving each represented scene equal weight within its group.}
\label{tab:heldout_hull}
\setlength{\tabcolsep}{2pt}
\begin{tabular*}{\linewidth}{@{\extracolsep{\fill}}lrrrr@{}}
\toprule
& \multicolumn{2}{c}{Inside hull} & \multicolumn{2}{c}{Outside hull} \\
\cmidrule(lr){2-3}\cmidrule(l){4-5}
Method & PSNR$\uparrow$ & LPIPS$\downarrow$ & PSNR$\uparrow$ & LPIPS$\downarrow$ \\
\midrule
WRT & 18.14 & 0.4734 & 18.27 & 0.4861 \\
VGGT-X & 12.79 & 0.6778 & 13.39 & 0.7216 \\
GSFixer & 18.89 & 0.3855 & 18.87 & 0.4179 \\
\midrule
WRT + WM2 & 18.41 & 0.4374 & 18.77 & 0.4527 \\
VGGT-X + WM2 & 18.99 & 0.3891 & 18.21 & 0.4487 \\
\midrule
\method & \textbf{21.06} & \textbf{0.2634} & \textbf{21.22} & \textbf{0.3003} \\
\bottomrule
\end{tabular*}
\end{table}

\Cref{fig:heldout_camera_distance} groups the same 300 centers by distance to the nearest input camera. In the farthest quartile, \method reaches $20.19$~dB PSNR and $0.3126$ LPIPS, compared with $18.00$~dB and $0.4359$ for VGGT-X + WM2, the strongest baseline in this group.

\begin{figure*}[t]
\centering
\includegraphics[width=.86\linewidth]{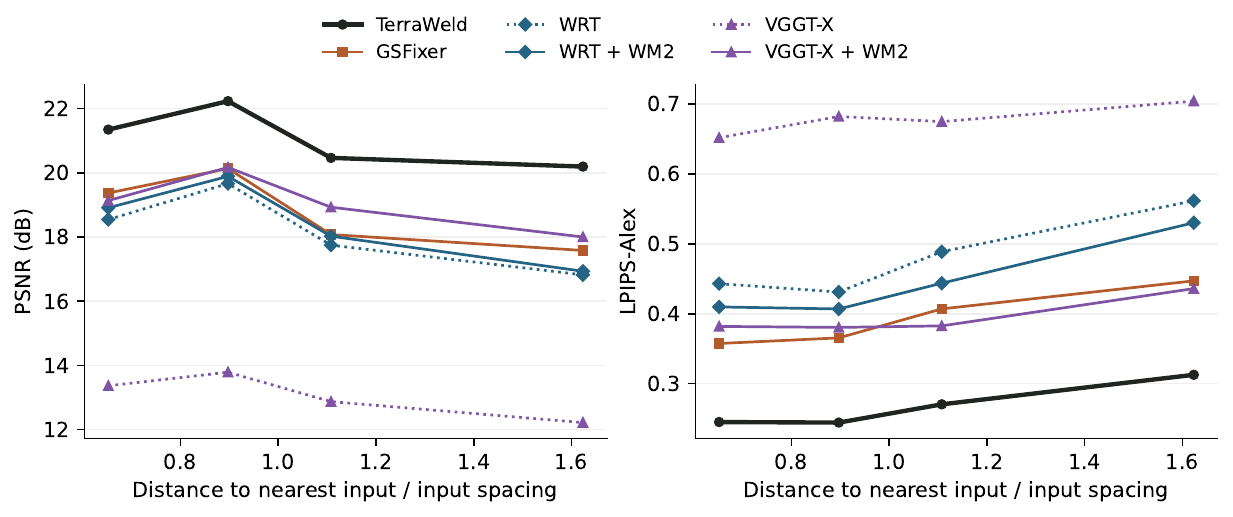}
\caption{\textbf{Held-out image metrics versus input-camera distance.} We divide the 300 centers into four equal groups by normalized distance. Each point is plotted at the median distance of its 75 centers and gives equal weight to the scenes in that group. The quartiles span 29, 28, 27, and 28 scenes, respectively.}
\label{fig:heldout_camera_distance}
\end{figure*}

\subsection{Evaluation at 1,000 Exploration Views}
\label{sec:supp_additional_centers}

\paragraph{Quality away from the test cameras.}
We place 20 additional panorama centers per scene on a graph derived from the 18 camera poses. Depth from at least two input panoramas determines clearance. Positions are shared across methods and selected before scoring, independently of the final reconstructed geometry. Across these 1,000 centers, \method has the highest mean CLIP-IQA+ and aesthetic scores (\cref{tab:baseline_additional}).
We also group these same centers by the three-dimensional convex hull of the 12 input cameras and by normalized nearest-input distance, using the normalization above. The distance quartile boundaries are 0.298, 0.463, and 0.725. We average faces within centers, centers within each scene and group, then represented scenes equally. \method has the highest mean on both metrics in each hull group and each distance quartile. Exterior centers lie a median 0.054 input spacings from the hull (max 0.862), so this compares nearby unseen-view quality rather than distant extrapolation.

\begin{table*}[t]
\centering\footnotesize
\caption{\textbf{Image quality at additional viewpoints, grouped by camera position.} Each entry gives CLIP-IQA+ / CLIP Aesthetic (both $\uparrow$), using six faces at each of 20 common centers per scene. Neither metric requires a reference image. Parentheses give centers/scenes. Q1--Q4 order the 1,000 centers from nearest to farthest input-camera distance. Hull membership uses a numerical tolerance of $10^{-4}$ input spacings, including coplanar input cameras.}
\label{tab:baseline_additional}
\setlength{\tabcolsep}{2pt}
\begin{tabular*}{\textwidth}{@{\extracolsep{\fill}}lrrrrrrr@{}}
\toprule
& All & \multicolumn{2}{c}{Input-camera hull} & \multicolumn{4}{c}{Normalized nearest-input distance} \\
\cmidrule(lr){3-4}\cmidrule(l){5-8}
Method & (1,000/50) & Inside (446/48) & Outside (554/50) & Q1 (250/49) & Q2 (250/49) & Q3 (250/50) & Q4 (250/44) \\
\midrule
WRT & 0.3575 / 5.051 & 0.3583 / 5.070 & 0.3552 / 5.034 & 0.3607 / 5.058 & 0.3639 / 5.102 & 0.3570 / 5.043 & 0.3461 / 4.985 \\
VGGT-X & 0.3820 / 4.777 & 0.3810 / 4.767 & 0.3816 / 4.758 & 0.3901 / 4.800 & 0.3849 / 4.808 & 0.3845 / 4.792 & 0.3680 / 4.735 \\
GSFixer & 0.4201 / 5.420 & 0.4177 / 5.423 & 0.4195 / 5.403 & 0.4519 / 5.524 & 0.4345 / 5.468 & 0.4115 / 5.404 & 0.3891 / 5.305 \\
\midrule
WRT + WM2 & 0.3790 / 5.139 & 0.3800 / 5.145 & 0.3763 / 5.120 & 0.3856 / 5.179 & 0.3872 / 5.179 & 0.3814 / 5.137 & 0.3640 / 5.053 \\
VGGT-X + WM2 & 0.4521 / 5.348 & 0.4489 / 5.350 & 0.4523 / 5.325 & 0.4724 / 5.396 & 0.4638 / 5.408 & 0.4492 / 5.327 & 0.4308 / 5.267 \\
\midrule
\method & \textbf{0.5427 / 5.607} & \textbf{0.5427 / 5.604} & \textbf{0.5412 / 5.592} & \textbf{0.5561 / 5.636} & \textbf{0.5521 / 5.623} & \textbf{0.5419 / 5.604} & \textbf{0.5301 / 5.573} \\
\bottomrule
\end{tabular*}
\end{table*}

\subsection{\texorpdfstring{Native-Resolution ($1024^2$) Results}{Native-Resolution Results}}
\label{sec:supp_native_res}

We render the same frozen reconstructions as in main-paper \cref{tab:baseline_heldout} at $1024\times1024$, using the same held-out camera poses, fields of view, and exploration paths. Both quality models score each full frame. \Cref{tab:iqa_native_resolution} reports all 50 scenes. \method has the highest mean MUSIQ and CLIP-IQA+ for both sets of cameras.

\begin{table}[t]
\centering\footnotesize
\caption{\textbf{Image quality at native $1024^2$ on 50 scenes.} The held-out centers and exploration paths match \cref{tab:baseline_heldout}. IQA denotes CLIP-IQA+. Higher is better.}
\label{tab:iqa_native_resolution}
\setlength{\tabcolsep}{2pt}
\begin{tabular*}{\linewidth}{@{\extracolsep{\fill}}lrrrr@{}}
\toprule
& \multicolumn{2}{c}{Held-out views} & \multicolumn{2}{c}{Exploration paths} \\
\cmidrule(lr){2-3}\cmidrule(l){4-5}
Method & MUSIQ & IQA & MUSIQ & IQA \\
\midrule
WRT & 39.37 & 0.3522 & 42.99 & 0.3435 \\
VGGT-X & 36.06 & 0.3926 & 37.57 & 0.4007 \\
GSFixer & 46.08 & 0.3772 & 50.10 & 0.3967 \\
WRT + WM2 & 41.20 & 0.3532 & 45.48 & 0.3494 \\
VGGT-X + WM2 & 44.93 & 0.4070 & 48.36 & 0.4300 \\
\method & \textbf{50.83} & \textbf{0.4796} & \textbf{55.08} & \textbf{0.5039} \\
\bottomrule
\end{tabular*}
\end{table}

\subsection{Generalization to WorldExpand}
\label{sec:supp_worldexpand}

\begin{figure*}[t]
  \centering
  \begin{minipage}{\textwidth}
    \centering\small
    \captionof{table}{\textbf{Reconstruction from one source panorama and four WorldExpand panoramas.} Scores cover all 50 scenes (200 held-out cube faces). \method{} uses the final Gaussians after 550 refinement updates. GSFixer uses a WM2 point-cloud initialization.}
    \label{tab:worldexpand_heldout}
    \setlength{\tabcolsep}{6pt}
    \begin{tabular*}{\textwidth}{@{\extracolsep{\fill}}lrrrrr@{}}
      \toprule
      Method & PSNR$\uparrow$ & SSIM$\uparrow$ & LPIPS-Alex$\downarrow$ & MUSIQ$\uparrow$ & CLIP-IQA+$\uparrow$ \\
      \midrule
      GSFixer & 15.553 & 0.4203 & 0.5297 & 50.777 & 0.3963 \\
      WRT + native DA3 & 15.846 & 0.4304 & 0.5246 & 48.463 & 0.3624 \\
      WRT + WM2 & 16.065 & 0.4380 & 0.5060 & 49.512 & 0.3607 \\
      VGGT-X + native VGGT & 13.957 & 0.3604 & 0.5784 & 48.004 & 0.4085 \\
      VGGT-X + WM2 & 16.275 & 0.4076 & 0.4710 & 52.442 & 0.4313 \\
      \midrule
      \method{} & \textbf{17.302} & \textbf{0.4852} & \textbf{0.4259} & \textbf{53.732} & \textbf{0.4954} \\
      \bottomrule
    \end{tabular*}
  \end{minipage}
  \par\medskip
  \includegraphics[width=\textwidth]{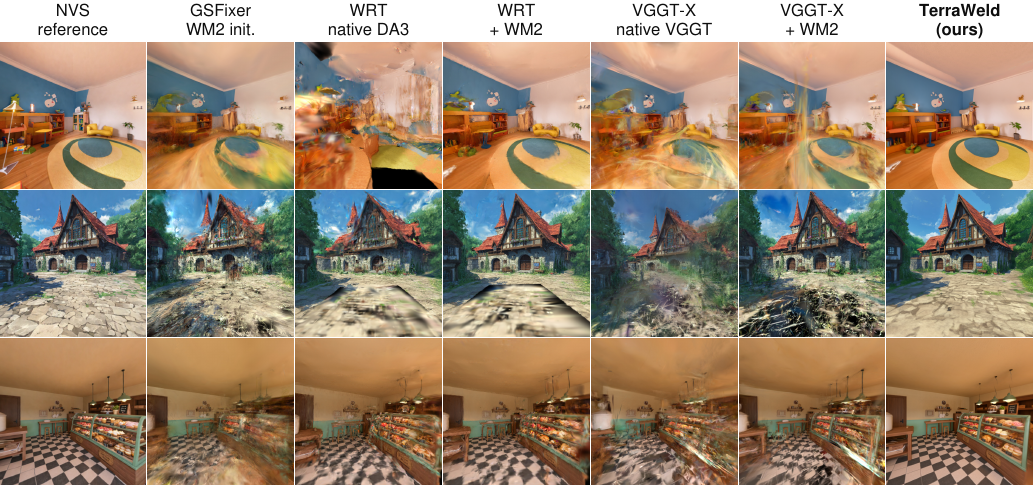}
  \caption{\textbf{Held-out reconstructions from WorldExpand inputs.} Each row compares the same camera pose across methods. From top to bottom, compare the curved rug pattern in the playroom, the paving stones in front of the half-timbered house, and the checkerboard floor in the bakery. The left column shows the held-out internal NVS reference. The right column shows the final \method{} Gaussians after 550 refinement updates.}
  \label{fig:worldexpand_heldout}
\end{figure*}

\paragraph{Reconstruction from WorldExpand panoramas.}
To test reconstruction with a different view generator, we reuse the same 50 source panoramas from Unreal Engine, Marble, and HY-Pano~2.0 described in \cref{sec:supp_benchmark_protocol}. Given each source panorama, WorldExpand~\cite{worldexpand} jointly generates four panoramas at new camera poses. All six methods reconstruct from the source panorama and these four generated views. For \method{}, \spotweld with \fixmodel refines the initialized Gaussians at the five input centers and 50 additional centers, taking ten consecutive updates per center for 550 updates in total, with fixed topology. We evaluate the final refined Gaussians, reporting quantitative results in \cref{tab:worldexpand_heldout} and qualitative comparisons in \cref{fig:worldexpand_heldout}.

\paragraph{Held-out reference and scoring.}
We take the evaluation panorama from the internal NVS model's existing 18-view sequence for the same scene. We select cameras by position before scoring. We retain non-source candidates whose distance from the source is at least half the maximum for that scene. After choosing the four expansion poses, we select the remaining candidate with the largest distance to its nearest input center, including the source. The RGB image at this pose is reserved for evaluation throughout view generation and reconstruction. At that pose, each method renders the front, right, back and left cube faces ($90^\circ$ field of view, $640\times640$ pixels). PSNR, SSIM and LPIPS-Alex compare those renders with the corresponding faces of the generated reference. MUSIQ and CLIP-IQA+ score renders directly.

\Cref{tab:worldexpand_heldout} averages the four faces within each scene and weights the 50 scenes equally. The final \method{} model reaches 17.302~dB PSNR and 0.4259 LPIPS-Alex, compared with 16.275~dB and 0.4710 for VGGT-X + WM2, and has the best mean score on each of the five reported metrics among the compared methods. \Cref{fig:worldexpand_heldout} shows three selected views.

\section{Ablation Studies of TerraAlign}
\label{sec:supp_ablation_align}
We expand the \alignmodel ablations in main-paper \cref{sec:ablation} with the depth-correction protocol, a prior alignment method, independent surface-separation measurements, and Unreal Engine geometry references.

\subsection{Depth-Correction Granularity}
\label{sec:supp_align_granularity}

\paragraph{Input cameras.}
The surface-separation and depth-correction studies in \cref{tab:main_surface_separation,tab:main_depth_parameterization} use the same 50 scenes as the main reconstruction benchmark (16 indoor and 34 outdoor; \cref{tab:baseline_heldout}). They use the same 12 input panorama IDs per scene. The six reserved panorama centers remain held out for image evaluation; their RGB does not enter either alignment study.

\paragraph{Depth-correction parameterization.}
For \cref{tab:main_depth_parameterization}, we evaluate all 50 scenes of the reconstruction benchmark in \cref{sec:setup} (16 indoor and 34 outdoor). We compute RoMa v2 matches only on the 12 input panoramas per scene. On each cube face, a fixed hash assigns $4\times4$-pixel blocks to the holdout set at a rate of $15\%$. We withhold a match from the fitting loss if either endpoint lies in a held-out block. All six variants use the same initial depths, cameras, matches, and split. The patch variants interpolate a $64\times64$ grid on each $800\times800$ face. The per-pixel variant fits a scale and shift at each pixel.
Each variant uses the same regularization weights and 300 Adam updates. We measure the Euclidean distance between the two backprojected points of each match (\cref{eq:gap}). The mean reduction in normalized held-out P50 for patch-wise scale and shift is $0.2971$ relative to per-face scale and shift and $0.3239$ relative to per-pixel scale and shift.

\subsection{Comparison with Hedman--Kopf}
\label{sec:supp_align_hk}

\paragraph{Comparison with prior depth alignment.}
Hedman and Kopf jointly estimate camera poses and spatially varying depth corrections in \href{https://doi.org/10.1145/3197517.3201384}{\emph{Instant 3D Photography}} (2018). We reimplement their inverse-depth deformation (Eqs.~5--8), fixing the supplied cameras for both methods. The baseline fits its scale and shift grids by minimizing robust reprojection error with a smoothness penalty. \alignmodel fits the 3D distance between backprojected matches and regularizes surface shape, normals, and cube-face seams (\cref{eq:align_total}). Both use the same WM2 depths, RoMa correspondences, and spatial holdout split described above.

\begin{table}[t]
  \centering\footnotesize
  \caption{\textbf{Cross-view geometry in 50 generated scenes.} For held-out RoMa matches, we normalize each scene's 3D gap percentiles by the corresponding raw WM2 values. On 7,316 independent SIFT tracks, $W_{95}$ measures surface separation along the initial normal as a percentage of camera-to-point distance (\cref{eq:surface_separation}). We average scenes equally. Lower is better.}
  \label{tab:heldout_depth_deformation}
  \setlength{\tabcolsep}{3pt}
  \begin{tabular*}{\linewidth}{@{\extracolsep{\fill}}lrrr@{}}
    \toprule
    & \multicolumn{2}{c}{3D gap / raw} & SIFT width \\
    \cmidrule(lr){2-3}\cmidrule(l){4-4}
    Depth method & P50 & P90 & $W_{95}$ (\%) \\
    \midrule
    Raw WM2 & 1.0000 & 1.0000 & 3.6353 \\
    Hedman--Kopf ($5{\times}5$) & 0.8280 & 0.9933 & 4.0485 \\
    Hedman--Kopf ($64{\times}64$) & 0.7155 & 0.9568 & 3.2337 \\
    \alignmodel ($64{\times}64$) & \textbf{0.5860} & \textbf{0.8278} & \textbf{1.2354} \\
    \bottomrule
  \end{tabular*}
\end{table}

At the same $64{\times}64$ grid resolution (\cref{tab:heldout_depth_deformation}), \alignmodel reduces the normalized 3D gap by $18.1\%$ at P50 and $13.5\%$ at P90, with lower error in 48/50 and 50/50 scenes, respectively. Evaluating the same fitted depths on independent SIFT tracks gives a $61.8\%$ lower $W_{95}$, with narrower surface separation in 48/50 scenes. \Cref{fig:hk_roaming_examples} shows two selected views of the refined reconstructions.

\begin{figure*}[t]
  \centering
  \includegraphics[width=.94\textwidth]{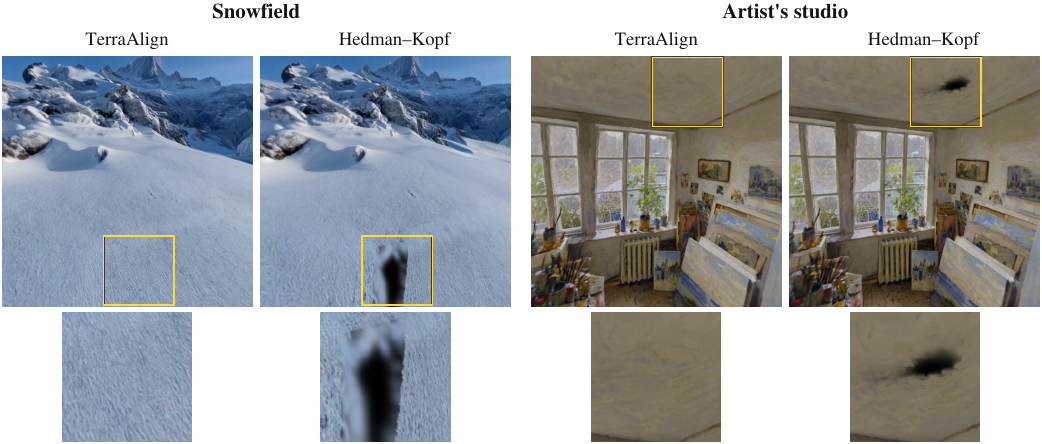}
  \caption{\textbf{Selected views with fewer local artifacts under \alignmodel.} From a 50-scene camera-path comparison, we show two examples at matched camera poses. In the Hedman--Kopf renderings, a dark streak interrupts the snow surface and a dark patch appears on the studio ceiling. Each method uses a $64{\times}64$ depth grid, the same \initmodel weights, and the same 620-step refinement schedule. Below each view, we enlarge the $144{\times}144$-pixel region marked in yellow.}
  \label{fig:hk_roaming_examples}
\end{figure*}

\subsection{Cross-View Surface Separation Analysis}
\label{sec:supp_ba_surface_separation}

\paragraph{Surface-separation width.}
We match SIFT features across $800^2$ input cube faces from different panorama centers. Mutual matches must pass a descriptor ratio of 0.75, a three-pixel symmetric epipolar check, positive triangulated depths, and a minimum parallax of $1^\circ$. We keep tracks with at least three distinct centers, one observation per center, and at least two match edges per observation. We fix tracks using input RGB and camera poses before measuring either depth field.

For track $t$, let $\mathbf n_t^0$ denote the initial local normal at its anchor pixel. We backproject the camera-$Z$ depths to world points $\mathbf X_{tv}$ and use the median initial camera-to-point distance $\ell_t^0=\operatorname{median}_v\|\mathbf X_{tv}^0-\mathbf c_v\|_2$ for normalization. For each depth field, we project the points onto the same normal, giving $Z_t=\{(\mathbf n_t^0)^\top\mathbf X_{tv}\}_v$. The relative separation width is
\begin{equation}
 w_t=100\,\frac{Q_{0.9}(Z_t)-Q_{0.1}(Z_t)}{\ell_t^0}.
 \label{eq:surface_separation}
\end{equation}
The anchor normal comes from a valid $5\times5$ initial-depth neighborhood with at most $5\%$ relative depth variation and normal--ray incidence of at least 0.2. We compute the median and 95th percentile of track widths within each scene, then average each statistic equally over scenes. All 7,316 tracks have valid widths in both depth fields. These input-image tracks measure alignment at textured surface regions.

\paragraph{Geometric disagreement in the inputs.}
Before alignment, we measure how far matched input pixels spread along the local surface normal when backprojected with their predicted depths. The mean fraction of tracks whose width exceeds $2\%$ of initial camera-to-point distance is $13.37\%$ indoors and $25.88\%$ outdoors (\cref{tab:ba_surface_50_threshold_summary}). This measure reflects both cross-view differences in the generated images and errors in the predicted depths.

The fraction wider than $2\%$ of initial camera-to-point distance falls from $21.88\%$ to $2.38\%$ (\cref{tab:ba_surface_50_threshold_summary}). On fixed RGB tracks, \alignmodel reduces median surface separation along the initial normals by $79.5\%$ (\cref{tab:main_surface_separation}).

\begin{table}[t]
  \centering\footnotesize
  \caption{\textbf{Effect of \alignmodel on cross-view surface separation.} We evaluate 7,316 tracks with 12 input panoramas per scene. $W_{50}$ and $W_{95}$ are scene-averaged median and 95th-percentile same-surface widths along initial normals (\% of initial camera-to-point distance).}
  \label{tab:main_surface_separation}
  \setlength{\tabcolsep}{2pt}
\begin{tabular*}{\linewidth}{@{\extracolsep{\fill}}lrrrrr@{}}
\toprule
 & & \multicolumn{2}{c}{$W_{50}$ (\%) $\downarrow$} & \multicolumn{2}{c}{$W_{95}$ (\%) $\downarrow$} \\
Scenes & Tracks & Before & \alignmodel & Before & \alignmodel \\
\midrule
Indoor (16) & 1,761 & 0.934 & \textbf{0.240} & 2.801 & \textbf{1.247} \\
Outdoor (34) & 5,555 & 1.371 & \textbf{0.258} & 4.028 & \textbf{1.228} \\
\midrule
All (50) & 7,316 & 1.231 & \textbf{0.252} & 3.635 & \textbf{1.2354} \\
\bottomrule
\end{tabular*}

\end{table}

\begin{table}[t]
\centering\footnotesize
\caption{\textbf{Fixed-track separation thresholds on the main 50-scene benchmark.} Each entry is the scene-mean percentage of tracks wider than the given percentage of initial camera-to-point distance. Both stages use the same fixed tracks from the same 12 input panoramas per scene.}
\label{tab:ba_surface_50_threshold_summary}
\setlength{\tabcolsep}{2pt}
\begin{tabular*}{\linewidth}{@{\extracolsep{\fill}}llrrrr@{}}
\toprule
Scenes & Stage & $S_{0.5}$ & $S_1$ & $S_2$ & $S_5$ \\
\midrule
Indoor (16) & Before & 77.06 & 44.03 & 13.37 & 1.53 \\
Indoor (16) & \alignmodel & 18.87 & 7.54 & 2.52 & 0.93 \\
Outdoor (34) & Before & 80.40 & 54.63 & 25.88 & 4.98 \\
Outdoor (34) & \alignmodel & 20.56 & 8.07 & 2.32 & 0.63 \\
\midrule
All (50) & Before & 79.33 & 51.24 & 21.88 & 3.87 \\
All (50) & \alignmodel & 20.02 & 7.90 & 2.38 & 0.73 \\
\bottomrule
\end{tabular*}
\end{table}

\paragraph{Cross-section visualization on 12 scenes.}
The cross-sections are an additional 12-scene diagnostic study with four UE, four photorealistic, and four stylized scenes. Each sequence supplies 13 panorama centers, with the first nine used as inputs and the final four held out. We report this study separately from the main 50-scene statistics. Each row of \cref{fig:ba_surface_slices} traces a narrow strip chosen on the initial geometry. The UE crop covers a continuous timber wall in Windmills. The UE, photorealistic, and stylized strips contain 486, 360, and 40 samples from five, six, and five panorama centers, respectively. The horizontal axis measures displacement along the surface tangent and the vertical axis displacement along its normal. We keep the same pixels, frame, depth normalization, and axis limits within each before/after pair.

\begin{figure*}[t]
\centering
\includegraphics[width=.94\textwidth]{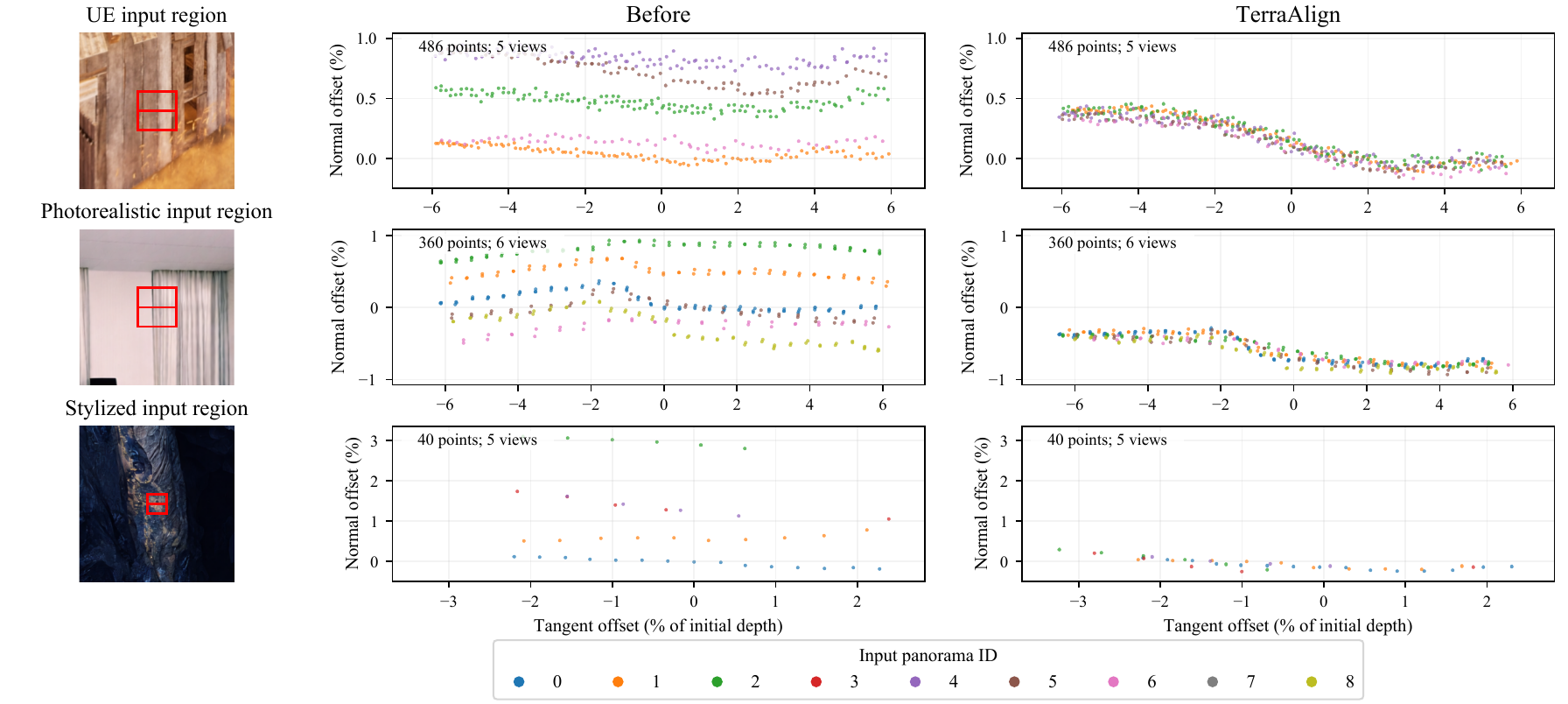}
\caption{\textbf{Cross-sections of input-depth geometry before and after \alignmodel.} Three matched examples from a separate 12-scene, nine-input study show UE, photorealistic, and stylized surfaces. Colors identify input cameras. Each before/after pair keeps the sampled pixels, local frame, depth normalization, and axis limits fixed. The timber-wall points form a narrower band after alignment. Main-benchmark statistics on 50 scenes with 12 inputs per scene are reported separately in \cref{tab:main_surface_separation}.}
\label{fig:ba_surface_slices}
\end{figure*}

\subsection{Geometry Evaluation on Unreal Engine}
\label{sec:supp_ue_geometry}

\paragraph{Separate UE ground-truth evaluation.}
We evaluate depth and normals on the four outdoor UE scenes from the separate 12-scene study, using its nine-input, four-held-out split. The input RGB views are rendered directly in Unreal Engine. Each held-out panorama supplies six cube faces, giving 24 evaluation views per scene. We convert UE radial depth to camera-axis depth for AbsRel and RMSE and use the same reference-valid mask for all models. Normals are computed from neighboring backprojected depth samples and compared by their unsigned angular difference on smooth reference surfaces. A missing predicted depth counts as zero depth and a missing predicted normal receives $90^\circ$ error. The two observation-fitting baselines in \cref{tab:ue_heldout_geometry} fit observed RGB for 630 updates from the indicated initialization. The last row applies full restoration-guided refinement from the first-row initialization.

\begin{table*}[t]
\centering
\small
\caption{\textbf{Depth-range sensitivity on the four outdoor UE scenes.} Fixed 50/100/200-meter radial-depth cutoffs use reference depth alone and are identical across methods. Percent valid reports retained pixels relative to the unrestricted reference-valid mask. Metrics first pool views within each scene, then give each scene equal weight. These are postprocessed existing renders, with no additional fitting or range selected by performance.}
\label{tab:story_depth_ranges}
\begin{tabular*}{\textwidth}{@{\extracolsep{\fill}}rlrrrrr@{}}
\toprule
Range (m) & Variant & Scenes & Valid (\%) & AbsRel$\downarrow$ & RMSE (m)$\downarrow$ & Normal ($^\circ$)$\downarrow$ \\
\midrule
50 & Before refinement & 4 & 80.5 & 0.086 & 4.757 & 24.825 \\
50 & \initmodel{} + fit & 4 & 80.5 & 0.081 & 4.302 & 29.814 \\
50 & Conventional + fit & 4 & 80.5 & 0.075 & 2.592 & 31.329 \\
50 & \method & 4 & 80.5 & 0.066 & 3.831 & 24.250 \\
\midrule
100 & Before refinement & 4 & 91.3 & 0.091 & 5.667 & 24.683 \\
100 & \initmodel{} + fit & 4 & 91.3 & 0.087 & 5.294 & 29.890 \\
100 & Conventional + fit & 4 & 91.3 & 0.082 & 4.048 & 31.350 \\
100 & \method & 4 & 91.3 & 0.072 & 4.748 & 24.135 \\
\midrule
200 & Before refinement & 4 & 97.2 & 0.093 & 7.521 & 24.727 \\
200 & \initmodel{} + fit & 4 & 97.2 & 0.089 & 7.649 & 30.280 \\
200 & Conventional + fit & 4 & 97.2 & 0.086 & 7.911 & 32.261 \\
200 & \method & 4 & 97.2 & 0.074 & 6.997 & 24.052 \\
\bottomrule
\end{tabular*}
\end{table*}

\begin{table}[t]
\centering\footnotesize
\caption{\textbf{Separate four-scene Unreal Engine geometry study.} We compare reconstructed depth and normals with ground truth at the last four panorama centers in each scene. Normal is unsigned angular error. Thin is AbsRel on foreground depth ridges. Lower is better in all columns.}
\label{tab:ue_heldout_geometry}
  \setlength{\tabcolsep}{.5pt}
  \begin{tabular*}{\linewidth}{@{\extracolsep{\fill}}lrrrr@{}}
    \toprule
    & & RMSE & Normal & \\
    Variant & AbsRel & (m) & ($^\circ$) & Thin \\
    \midrule
    Before refinement & 0.098 & 166.697 & 24.996 & 0.308 \\
    \initmodel + fit & 0.095 & 167.047 & 30.659 & 0.282 \\
    Conventional + fit & 0.093 & 169.492 & 32.733 & 0.255 \\
    \method & 0.079 & 166.664 & 24.311 & 0.262 \\
    \bottomrule
  \end{tabular*}

\end{table}

On four outdoor Unreal Engine scenes, refinement lowers mean absolute relative depth error from $0.098$ to $0.079$ and normal error from $24.996^\circ$ to $24.311^\circ$. Depth improves in three scenes and normals in all four. Full-range RMSE changes little.

Full-range RMSE is sensitive to distant returns near depth discontinuities. \Cref{tab:story_depth_ranges} applies three fixed cutoffs to the UE reference radial depth and reports the fraction of valid pixels each retains. Within 100~m, for example, refinement lowers RMSE from $5.667$ to $4.748$~m on the retained $91.3\%$ of pixels.

\section{Ablation Studies of TerraInit}
\label{sec:supp_ablation_init}
Following the depth studies, we detail the joint controls and pretrained-initializer comparison underlying the \initmodel ablations in main-paper \cref{sec:ablation}.

\label{sec:supp_components}
\subsection{Depth and Initialization Ablation}
\label{sec:supp_init_joint_controls}

\paragraph{Depth and initialization controls.}
The four conditions in \cref{tab:init50} use the same 50 scenes and a target budget of 6.5M Gaussians including sky Gaussians. Each visits 12 input and 50 additional centers, taking ten updates per center (620 total). They share \fixmodel weights, view sampling, fixed topology, and degree-zero spherical harmonics, with restored targets generated at $1024^2$. Additional target centers exclude held-out and scored trajectory poses.

Within each depth setting, the two initializers share Gaussian centers, ordering, and sky attributes. Conventional foreground attributes use source-pixel RGB, isotropic three-neighbor RMS scales, identity rotations, and opacity $0.1$. Raw and coordinated depths each use the native grid selection and filtering, so their contrasts include changes in selected centers. The combined condition uses the main-benchmark models in \cref{tab:baseline_heldout}. With conventional initialization, alignment improves PSNR in 48 of 50 scenes.

\subsection{Comparison with SplatAnything}
\label{sec:supp_initializer_voxel20}

\begin{figure*}[t]
\centering
\includegraphics[width=\textwidth]{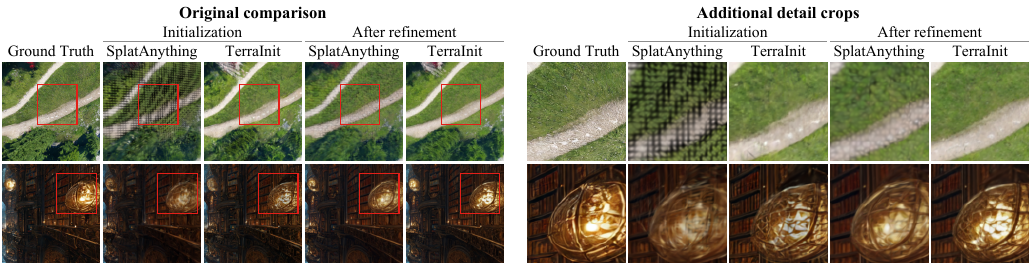}
\caption{\textbf{Full comparisons for the \initmodel detail crops.} Grass and library views (left) and matched detail crops (right) compare SplatAnything and \initmodel before and after refinement with the same aligned depths and cameras. Red boxes locate the crops shown in \cref{fig:initializer_comparison}.}
\label{fig:initializer_comparison_full}
\end{figure*}

\begin{table*}[t]
\centering\small
\caption{\textbf{Pretrained initialization and refinement on 50 scenes.} Full-image metrics use all six held-out panoramas. Nearfield uses common input-geometry masks. IQA denotes CLIP-IQA+ and Aes. denotes CLIP Aesthetic. Bold marks the better scene mean within each stage.}
\label{tab:initializer_voxel20_full}
\setlength{\tabcolsep}{2.2pt}
\begin{tabular*}{\textwidth}{@{\extracolsep{\fill}}llrrrrrrrrr@{}}
\toprule
& & \multicolumn{6}{c}{Full image} & \multicolumn{3}{c}{Nearfield} \\
\cmidrule(lr){3-8}\cmidrule(l){9-11}
Stage & Initializer & PSNR$\uparrow$ & SSIM$\uparrow$ & LPIPS$\downarrow$ & MUSIQ$\uparrow$ & IQA$\uparrow$ & Aes.$\uparrow$ & PSNR$\uparrow$ & SSIM$\uparrow$ & LPIPS$\downarrow$ \\
\midrule
Initial & SplatAnything & 19.993 & 0.5603 & 0.3136 & 53.04 & 0.4746 & 5.382 & 19.786 & \textbf{0.4699} & 0.3742 \\
 & \initmodel & \textbf{20.228} & \textbf{0.5637} & \textbf{0.2974} & \textbf{55.09} & \textbf{0.4939} & \textbf{5.466} & \textbf{19.865} & 0.4681 & \textbf{0.3373} \\
\midrule
Refined & SplatAnything & 20.864 & 0.5844 & 0.2728 & 55.50 & \textbf{0.5337} & 5.551 & \textbf{20.564} & 0.4987 & 0.3351 \\
 & \initmodel & \textbf{21.035} & \textbf{0.5921} & \textbf{0.2674} & \textbf{55.70} & 0.5318 & \textbf{5.587} & 20.534 & \textbf{0.5034} & \textbf{0.3201} \\
\bottomrule
\end{tabular*}

\end{table*}

\paragraph{Evaluation setup.}
We evaluate all 50 scenes of the main benchmark, each with 12 input and six held-out panoramas. SplatAnything uses voxel size $0.003$. Both initializers receive the same aligned input depths and cameras, retaining their native input-face resolutions ($616^2$ and $624^2$) and predicted Gaussian counts. Each initializer is evaluated before refinement and after the same 620-update procedure, using \fixmodel{}. Each model generates restored targets from its own current rendering. The SplatAnything initial models on the earlier 20-scene cohort are reused, and its remaining 30 initial models are newly generated; all 50 SplatAnything refinements use \fixmodel. Each \initmodel{} initial model is paired with its corresponding refined model. This comparison covers complete pretrained recipes. Mean native model sizes are $4.998$ million Gaussians for SplatAnything and $5.029$ million for \initmodel.

\paragraph{Common nearfield regions.}
We project the input-only aligned geometry into the held-out cameras using a z-buffer and select the nearest quarter of valid projected foreground pixels in each face. The same masks apply to both methods and stages. Empty masks exclude only the corresponding nearfield measurement. SSIM and spatial AlexNet LPIPS are computed on full RGB images before averaging their maps within these masks. We average faces within panorama centers, centers within scenes, and all 50 scenes equally. Scene-paired bootstrap intervals use 10,000 resamples with seed 20261116.

\paragraph{Differences before and after refinement.}
\Cref{tab:initializer_voxel20_pairs} reports the signed LPIPS differences, paired intervals, and wins. The full-image and nearfield metrics cover all scenes and both stages. After refinement, the mean \initmodel-minus-SplatAnything difference is $+0.1911$ for MUSIQ (paired 95\% interval $[-0.4063,0.7505]$) and $-0.0019$ for CLIP-IQA+ ($[-0.0063,0.0024]$). Both intervals span zero. At initialization, the corresponding gains are $2.0526$ ($[1.0360,3.0380]$) and $0.0193$ ($[0.0097,0.0286]$).

\begin{table}[t]
\centering\footnotesize
\caption{\textbf{Paired LPIPS differences on 50 scenes.} Differences are \initmodel minus SplatAnything. Intervals use 10,000 scene bootstrap samples. Wins count lower LPIPS for \initmodel.}
\label{tab:initializer_voxel20_pairs}
\setlength{\tabcolsep}{1.5pt}
\begin{tabular*}{\linewidth}{@{\extracolsep{\fill}}llrrr@{}}
\toprule
Stage & Region & $\Delta$ & 95\% interval & Wins \\
\midrule
Initial & Full & $-0.0162$ & $[-0.0223,-0.0102]$ & 37/50 \\
Initial & Near & $-0.0369$ & $[-0.0462,-0.0279]$ & 42/50 \\
Refined & Full & $-0.0054$ & $[-0.0098,-0.0010]$ & 31/50 \\
Refined & Near & $-0.0151$ & $[-0.0221,-0.0083]$ & 37/50 \\
\bottomrule
\end{tabular*}

\end{table}

\paragraph{Opacity coverage.}
Before refinement, the mean fraction of common nearfield pixels with opacity below $0.5$ is $1.120\%$ for SplatAnything and $0.691\%$ for \initmodel. The latter is lower in 35/50 scenes, with a paired median difference of $-0.136$ percentage points. After refinement, the mean fraction of common nearfield pixels with opacity below $0.5$ is $0.115\%$ for SplatAnything and $0.009\%$ for \initmodel. The latter is lower in 47/50 scenes, with a paired median difference of $-0.014$ percentage points.
The per-view masks retain their pixel denominators, and the coverage result is an image-space diagnostic. The grass and library examples in \cref{fig:initializer_comparison} retain their selected cameras and crop windows and use the model chains evaluated here. \Cref{fig:initializer_comparison_full} provides the full comparisons and crop locations for the grass and library examples. The examples were selected after inspecting held-out renders and paired view-level LPIPS. Each comparison uses matched cameras and crop coordinates.

\section{TerraFix and 3D Spot-Welding Ablations}
\label{sec:supp_ablation_weld}
We extend main-paper \cref{sec:ablation} from rendering restoration to its effect on scene refinement, then examine target reuse, visitation order, and the complete Difix3D+ refinement pipeline.

\subsection{TerraFix: Restoration and Refinement}
\label{sec:supp_repair_3d50}

\paragraph{Rendering restoration evaluation.}
All restoration-model comparisons and perceptual-loss ablations use the same 200 test images from 50 DL3DV scenes excluded from task-specific training and model development. We score rounded uint8 PNGs against the captured targets using full-image RGB PSNR, SSIM, and LPIPS-VGG. Scores are averaged within each scene and then equally across scenes.
The cropped examples in \cref{fig:restoration_losses_full} show a held-out example and a development example, respectively.
Training settings and perceptual objectives are in \cref{sec:supp_impl_fix}, and main-paper \cref{tab:difix_main_comparison} compares the single-step loss variants.

\paragraph{Effect on 50-scene refinement.}
We keep the Gaussian initialization and refinement schedule fixed and change only the restoration model used to generate supervision (official DiFix~\cite{wu2025difix3d} or \fixmodel{}). \Cref{tab:repair_model_3d50} reports the resulting held-out rendering quality, and \cref{fig:repair_model_3d_patterns} shows matched crops of the refined scenes.

\begin{table}[t]
\centering\footnotesize
  \caption{\textbf{Effect of \fixmodel on 3D refinement.} Both models share initialization and the refinement budget. Scores are scene means over validation views with AlexNet LPIPS.}
  \label{tab:repair_model_3d50}
  \setlength{\tabcolsep}{3pt}
  \begin{tabular*}{\linewidth}{@{\extracolsep{\fill}}lrrr@{}}
    \toprule
    Restoration model & PSNR$\uparrow$ & SSIM$\uparrow$ & LPIPS$\downarrow$ \\
    \midrule
    Official DiFix & 20.138 & 0.5508 & 0.2964 \\
    \textbf{\fixmodel{} (Ours)} & \textbf{21.035} & \textbf{0.5921} & \textbf{0.2674} \\
    \bottomrule
  \end{tabular*}%
\end{table}

For the 50-scene comparisons (\cref{tab:baseline_heldout,tab:repair_model_3d50}), we use the same final GAN-trained \fixmodel{} with EMA weights for restoration. Both conditions share the eight-rank initialization, optimizer and random states, input-only camera positions, and per-location reference tensors. They follow the 620-update online schedule (Schedule A in \cref{tab:weld12_full}). There are 12 input and 50 additional locations, with ten Gaussian updates per location. Restored targets are generated using \fixmodel. The official-DiFix and \fixmodel conditions use the same split and view identities. Every model is evaluated on the same 36 held-out $512^2$ faces. Scores use original PLY renderings, with equal face/position counts and equal scene weights; SPZ is exported separately and validated by reading it back.

Across the 50 scenes, replacing official DiFix with \fixmodel{} increases mean PSNR by $0.8972$~dB and mean SSIM by $0.0413$ and reduces mean LPIPS by $0.0290$. The \method{} results in \cref{tab:baseline_heldout} and the \fixmodel{} row in \cref{tab:repair_model_3d50} share the same 50 models; the initialization and refinement-schedule studies also use \fixmodel{}.

\subsection{3D Spot-Welding: Refinement Schedules}
\label{sec:supp_weld_schedules}

\begin{table*}[t]
\centering\small
\caption{\textbf{Refinement on 12 scenes.} Both panels evaluate the same models. Because exploration paths have no paired ground-truth references, reference-based metrics (PSNR, SSIM, LPIPS, and reference gradient error Detail) are omitted (--) in (b); temporal metrics (AEPE and DROID) apply only to exploration paths and are omitted (--) in (a). Grad.\ measures the difference in gradients between rendered views after reprojection.}
\label{tab:weld12_full}
\setlength{\tabcolsep}{4pt}
\begin{tabular*}{\textwidth}{@{\extracolsep{\fill}}lrrrrrrrrr@{}}\toprule
Schedule & PSNR$\uparrow$ & SSIM$\uparrow$ & LPIPS$\downarrow$ & IQA$\uparrow$ & Aes.$\uparrow$ & Grad.$\downarrow$ & Detail$\downarrow$ & AEPE$\downarrow$ & DROID$\downarrow$ \\
\midrule
\multicolumn{10}{@{}l}{\textit{(a) Held-out views}}\\
A. Online, ten steps & 19.829 & 0.5562 & 0.2811 & 0.5395 & 5.462 & 0.009878 & 0.017524 & -- & -- \\
B. Refresh each step & 19.747 & 0.5504 & 0.2846 & 0.5398 & 5.450 & 0.010161 & 0.017750 & -- & -- \\
C. Bank, ten-step blocks & 19.948 & 0.5611 & 0.2811 & 0.5275 & 5.464 & 0.009124 & 0.016911 & -- & -- \\
D. Bank, round-robin & 19.940 & 0.5612 & 0.2793 & 0.5312 & 5.471 & 0.009130 & 0.016873 & -- & -- \\
E. Observed RGB only & 20.565 & 0.5853 & 0.2872 & 0.4853 & 5.376 & 0.009071 & 0.015801 & -- & -- \\
\midrule
\multicolumn{10}{@{}l}{\textit{(b) Exploration paths}}\\
A. Online, ten steps & -- & -- & -- & 0.5874 & 5.689 & 0.008651 & -- & 0.6369 & 0.1755 \\
B. Refresh each step & -- & -- & -- & 0.5878 & 5.685 & 0.008796 & -- & 0.6343 & 0.1699 \\
C. Bank, ten-step blocks & -- & -- & -- & 0.5791 & 5.692 & 0.008251 & -- & 0.6407 & 0.1802 \\
D. Bank, round-robin & -- & -- & -- & 0.5825 & 5.699 & 0.008339 & -- & 0.6440 & 0.1681 \\
E. Observed RGB only & -- & -- & -- & 0.5366 & 5.601 & 0.008123 & -- & 0.6400 & 0.2190 \\
\bottomrule\end{tabular*}
\end{table*}

\paragraph{Five refinement schedules.}
All restoration-based conditions in this schedule study use \fixmodel. After excluding three pilot scenes, we sampled four indoor and eight outdoor scenes by a fixed stratified hash from the 50-scene set. Within each scene, A--E share the same initial \alignmodel and \initmodel reconstruction, fixed topology, and 620 Gaussian updates. A is a controlled rerun of our online schedule. A and B have the same sequence of 12 observed and 50 additional positions. B uses the same restoration references as A but regenerates the primary restored targets before each update.
C and D share 62 target sets generated from the common initialization. C fits each set for ten successive updates. D cycles through all sets ten times with one update per visit and the same cumulative samples per position. E fits RGB from the 12 observed centers only.

The held-out evaluation covers 2,160 views. We subsequently evaluated the same 60 final models at 300 trajectory poses per scene, yielding 180 clips and 18,000 frames. None of the 3,600 scored scene poses coincides with an observed or additional target center. The primary trajectory comparison is A versus E on per-frame CLIP-IQA+. Secondary measures include aesthetic score, SEA-RAFT forward--backward flow-cycle error~\cite{wang2024searaft}, and DROID-SLAM tracking reprojection error~\cite{teed2021droid}. These paths have no independent reference frames.

\paragraph{Cross-view gradients.}
We reproject gradients between views of a common surface using the initial geometry and masks shared by all methods. The trajectory analysis retains 1,569 view pairs with sufficient common visibility and texture. Smooth surfaces can yield small gradient differences, so we report this diagnostic alongside perceptual scores and, where available, reference-detail error.

\paragraph{Paired schedule comparisons.}
Our primary comparison, A versus E, gains $0.0508$ in mean trajectory CLIP-IQA+ while held-out PSNR falls by $0.736$~dB.

\emph{Target refresh (A versus B).} At the same locations and in the same order, reusing each restored set for ten updates yields a mean held-out LPIPS difference of $-0.00342$ (A minus B), with lower LPIPS in 11 of 12 scenes. The mean trajectory CLIP-IQA+ difference is $-0.00042$ (A minus B).

\emph{Visitation order (C versus D).} With identical targets generated from the initial scene, visiting each location once per round (D) lowers held-out LPIPS by $0.00179$ and raises trajectory CLIP-IQA+ by $0.00339$ relative to ten consecutive updates per location (C). Both changes hold in all 12 scenes. C gives a lower mean trajectory gradient error by $0.000088$.

\paragraph{Local blur on extrapolation paths.}
In a separate qualitative comparison, we render C and D along paths that extend beyond the input cameras. In the selected views in \cref{fig:schedule_extrapolation_cd}, the distant snowbank, vault ribs, and shrub leaf contours are more discernible under C. Under D, local blur obscures these details in the displayed views. One possible explanation is that restored targets from different locations place the same edge in slightly different positions. Switching targets after each update may soften that edge. Ten consecutive updates give the scene time to fit the edge at one location before switching. This local behavior motivates the ten-step blocks in our online schedule.

\begin{figure*}[t]
\centering
\includegraphics[width=\textwidth]{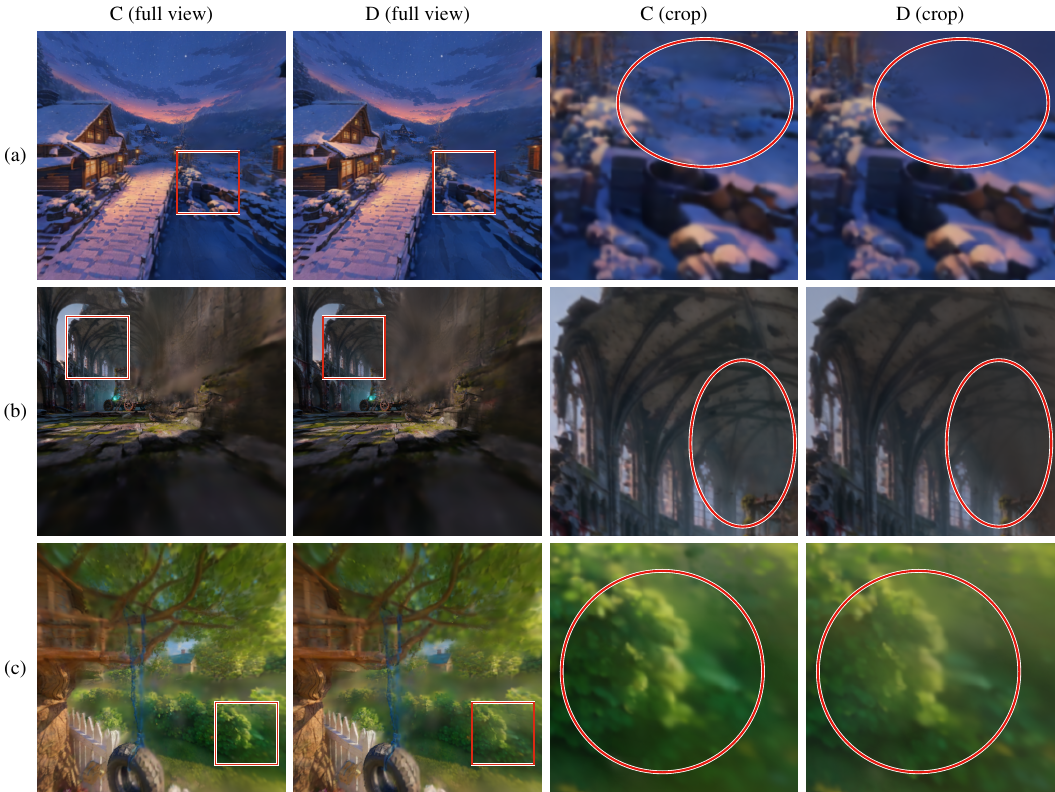}
\caption{\textbf{Local visibility under two refinement schedules.} C takes ten consecutive updates per location and D takes one per round, using the same frozen targets. Boxes locate the crops and ellipses mark the compared details. All three cameras lie outside the horizontal hull of the 12 input centers, and (b) also lies outside the hull of all 62 refinement centers.}
\label{fig:schedule_extrapolation_cd}
\end{figure*}

\paragraph{Restoration counts.}
Over 620 Gaussian updates, A generates 62 primary location-level target sets and B generates 620, a 90\% reduction in primary target generation with reuse. B reuses A's frozen input-center bank. All five schedules use eight NVIDIA RTX 4090 GPUs, following the main refinement configuration. C and D share a target bank generated from the common initialization.

\subsection{Comparison with Difix3D+}
\label{sec:continuous_difix}

\begin{figure*}[t]
\centering
\includegraphics[width=\textwidth]{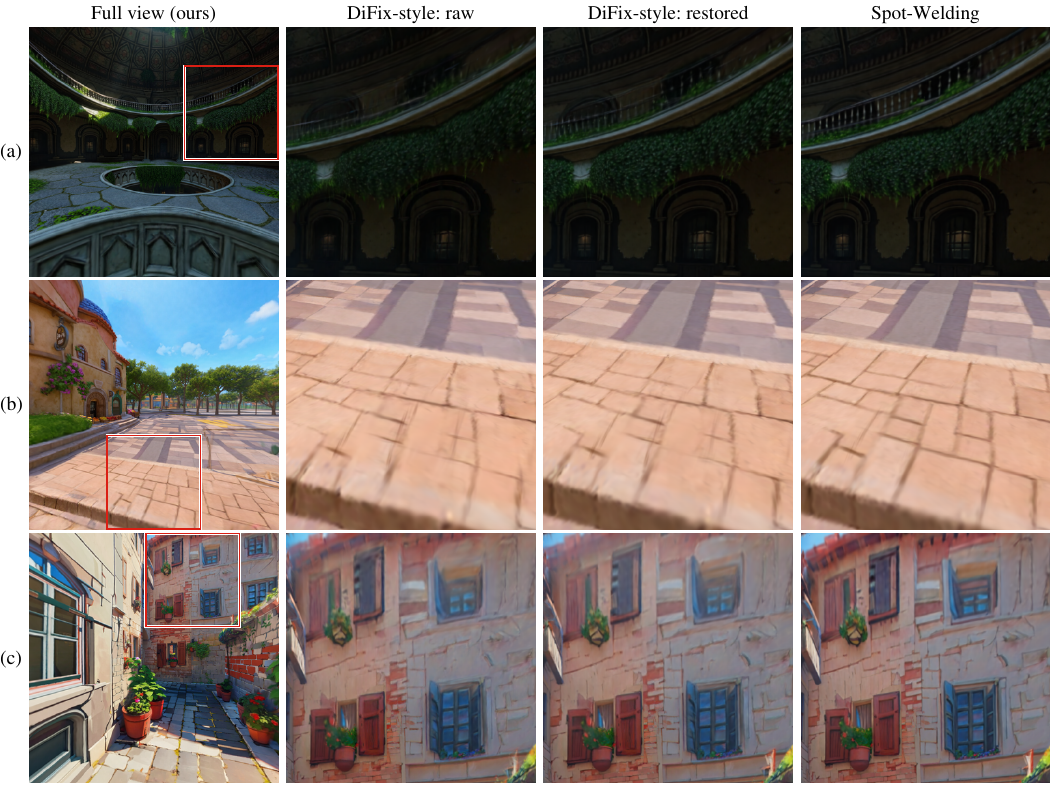}
\caption{\textbf{Local structural detail with matched restoration calls.} All three configurations share \fixmodel{}, initialization, 620 Gaussian updates, and 568 restoration calls per scene. DiFix-style controls use raw RGB or restored input-camera targets. The full \method{} views locate the identical crops from native $1024^2$ renderings. At these held-out cameras, \spotweld{} gives more discernible balcony balusters (a), paving seams (b), and window grids (c).}
\label{fig:heldout_restorer_swap}
\end{figure*}

\paragraph{Pipeline settings.}
The 16 scenes comprise the 12 target-reuse scenes and four selected by input-identifier hash (one indoor, three outdoor). Across these 16 scenes, \method{} uses \fixmodel{}. The Difix3D+ control shares the unoptimized Gaussians, fixed topology, batch size of eight, and 620 updates. It restores ten additional panorama centers after updates 1, 125, 249, 373, and 497. Updates sample original inputs or the latest restored set ($0.7/0.3$ probabilities; $1.5/0.3$ loss weights). Both pipelines directly render the final Gaussians at the same held-out cameras.

\begin{table}[t]
\centering\footnotesize
\caption{\textbf{Complete refinement pipelines on 16 scenes.} Both use 620 Gaussian updates and the same 36 validation faces per scene. Difix3D+ uses 300 restoration calls; \method{} uses 568. IQA and Aes.\ denote CLIP-IQA+ and CLIP Aesthetic.}
\label{tab:continuous_difix}
\setlength{\tabcolsep}{1.5pt}
\begin{tabular*}{\linewidth}{@{\extracolsep{\fill}}lrrr@{}}
\toprule
Pipeline & MUSIQ$\uparrow$ & IQA$\uparrow$ & Aes.$\uparrow$ \\
\midrule
Difix3D+ & 52.97 & 0.4755 & 5.420 \\
\method & \textbf{55.32} & \textbf{0.5248} & \textbf{5.448} \\
\bottomrule
\end{tabular*}
\end{table}

\paragraph{Comparison with the Difix3D+ pipeline.}
\Cref{tab:continuous_difix} compares complete pipelines from the same initial Gaussians with 620 updates. Official Difix3D+~\cite{wu2025difix3d} uses 300 restoration calls per scene and \method{} uses 568. The \method{} count includes input-center bank construction and duplicate parallel requests. Its restored targets are reused for consecutive updates at each location. \Cref{fig:heldout_restorer_swap} extends the separate matched-call comparison of three \fixmodel{} configurations in main-paper \cref{fig:continuous_difix_main}.

\paragraph{Visual quality and aesthetics.}
On all 576 held-out faces at $512^2$, with equal scene weights, \method{} gains $2.35$ MUSIQ (scene-paired bootstrap 95\% interval $[1.54,3.13]$) and $0.0493$ CLIP-IQA+ ($[0.0417,0.0566]$; \cref{tab:continuous_difix}). It scores higher on MUSIQ in 15 of 16 scenes and CLIP-IQA+ in all 16. Mean CLIP Aesthetic is $5.448$ versus $5.420$, a paired gain of $0.028$ (95\% bootstrap interval $[-0.017,0.071]$), with higher scores in 11 scenes.

\paragraph{Replacing DiFix with \fixmodel.}
With the Difix3D+ schedule and original RGB supervision fixed, substituting the 20k EMA \fixmodel{} for official DiFix slightly improves PSNR and SSIM in all 16 scenes; mean LPIPS, CLIP-IQA+, and MUSIQ are similar.
\paragraph{Native resolution.}
Both models score full $1024\!\times\!1024$ frames with reconstructions, camera poses, and fields of view fixed. On these 16 scenes, mean MUSIQ is $49.53$ for Difix3D+ versus $50.36$ for \method{} (higher in 10 scenes; paired gain $0.84$, 95\% interval $[-0.05,1.73]$). Mean CLIP-IQA+ is $0.4349$ versus $0.4723$, with \method{} higher in all 16 scenes. \Cref{sec:supp_native_res} reports the 50-scene results.

\FloatBarrier

\fi

\end{document}